\documentclass{article}
\usepackage{ijcai27}

\usepackage{times}
\usepackage{soul}
\usepackage{url}
\usepackage[hidelinks]{hyperref}
\usepackage[utf8]{inputenc}
\usepackage[small]{caption}
\usepackage{graphicx}
\usepackage{amsmath}
\usepackage{amsthm}
\usepackage{booktabs}
\usepackage{algorithm}
\usepackage{algorithmic}
\usepackage[switch]{lineno}

\usepackage{multirow}
\usepackage[table]{xcolor}
\usepackage{amssymb}
\usepackage{color}
\usepackage{booktabs}
\usepackage{cuted}

\title{PiPCount: Density-Point Feature Coupling for Open-World Counting}

\author{
Shun Peng$^1$
\and
Guangyi Xiao$^1$\footnote{Corresponding Author}\and
Hao Chen$^{1}$\And
Yi Kuang$^2$\\
\affiliations
$^1$College of Computer Science and Electronic Engineering, Hunan University\\
$^2$David R. Cheriton School of Computer Science, University of Waterloo\\
\emails
\{pengshun, gyxiao, chenhao\}@hnu.edu.cn,
y24kuang@uwaterloo.ca
}
\begin{document}

\maketitle

\begin{abstract}
    Methods in object counting adopt various supervised forms (points, boxes, density maps, and so on). Each with its own merits and limitations, motivating the search for complementary approaches. Among these, point-based method is promising, offering advantages in dense scenes and yielding reliable instance-level predictions. However, methods based on local features and point supervision provide no explicit object-extent or scale information, making large or sparse objects difficult to distinguish from the background. Density maps, in contrast, represent the scene as a continuous spatial distribution that inherently captures scale-related spacing, thereby supplying the context these methods lack. Therefore we proposed \textit{Pixel-level Point Counter} (PiPCount), which couple density features for point head, yielding a \textbf{19.48\%} validation MAE improvement for point counting. Building on this, we further introduce a \textit{spacing-aware matcher} that keeps point prediction robust in sparse scenes, and a \textit{density feature enhancer} that refines density features for point head. On the text-guided benchmarks, PiPCount surpasses point-based methods, attaining state-of-the-art performance across nearly all metrics. Code is available at \url{https://github.com/psbetter/PiPCount}.
\end{abstract}

\begin{figure}[t]
  \centering
  \includegraphics[width=\columnwidth]{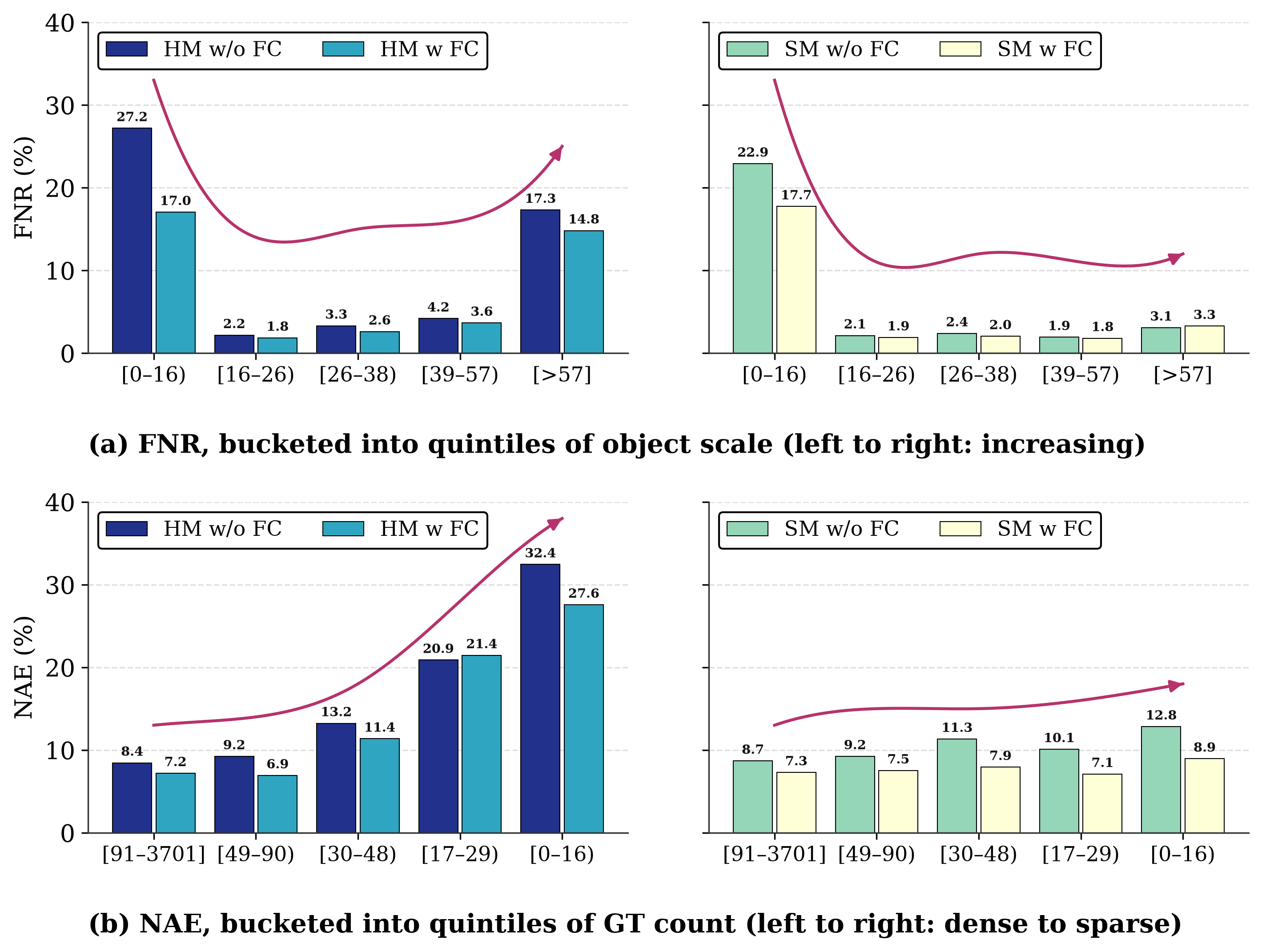}
  \caption{The problems addressed by PiPCount, presented from the perspectives of scale (a) and sparsity (b). Four variants are compared: the Hungarian Matcher (HM) and the Spacing-aware Matcher (SM), each with (w FC) and without (w/o FC). Data were analyzed on the FSCD-147 test set, with the False Negative Rate (FNR) and Normalized Absolute Error (NAE) used as evaluation metrics. A rising red trend line indicates poorer performance.}
  \label{motivate}
\end{figure}

% Main text
\section{Introduction}\label{intro}

Object counting has advanced to Few-Shot Class-agnostic counting (FSC) \cite{learn2count} and, more recently, to open world text-guided counting. Text-guided counting spans Zero-Shot Counting (ZSC) \cite{zeroshot}, driven by a category name, and Referring Expression Counting (REC) \cite{GroundingREC}, driven by a fine-grained description, neither of which requires category-specific training or exemplars. Despite sharing this text-query interface, existing text-guided counting methods differ fundamentally in their output forms: density maps, bounding boxes, or discrete points. This counting forms choice largely determines where each method succeeds and where it fails.

Each counting forms has its own merits and limitations. Detection-based methods localize objects via bounding boxes, whose explicit extent suits sparse and clearly bounded targets, yet degrade in crowded scenes under heavy occlusion and overlap \cite{GeCo,GeCo2}. Density-based methods regress a continuous density map whose integral yields the count and are robust to dense scenes and scale variation; however, density maps lack one-to-one instance correspondence, and their supervision weakly regulates mass allocation: it neither strictly constrains mass to instance centers nor prevents background leakage \cite{DM-Count}. Point-based prediction predicts a discrete set of instance points whose cardinality gives the count, yielding reliable instance-level predictions with explicit locations and confidence; yet existing point-based methods are mostly query-based, and their counting capacity is capped by a fixed number of decoder queries \cite{CountGD}. Pixel-level point prediction, which densely predicts points over the spatial grid, removes this query bottleneck and thus offers the most promising backbone \cite{p2pnet}. These complementary strengths of counting forms have further motivated fusion methods such as density-point modeling \cite{DualCount}, detect-and-verify \cite{DAVE}, and density-assisted detection \cite{CAD}. 

We proposed a novel approach PiPCount (Figure \ref{model}) that complements points with density maps. PiPCount adopted density \textbf{Feature Coupling (FC)} and a \textbf{Spacing-aware Matcher (SM)} to compensate for the limitations of point-based counting form. A point carries no object size, and its one-to-one matching (such as Hungarian Matcher) is typically scale-agnostic \cite{CAD}, so it lacks the extent and scale context that large or sparse objects require, and its error grows as objects become larger and sparser. In Figure \ref{motivate}, we illustrate this issue through quantitative analysis focused on bucketed object scale and sparsity. From the results shown in the figure, we can discern two points. Firstly, as shown by the upward trend indicated by the red trend line, the plain Hungarian Matcher (HM) exhibits higher FNR on large objects (scale greater than 57 pixels, $[>57]$) and higher NAE in sparse scene. Conversely, SM performed better in the same scenario. Second, FC benefits from the inclusion of density map supervision, which enhances the model's performance in the aforementioned two aspects. Density maps, are a well-established representation in counting frameworks, offering stable spatial distribution and contextual awareness; they thus endow point prediction with object discriminability and spacing-aware distance.

Density-map supervision has well-known limitations (such as background leakage). we further adapt the density features both intra-scale and inter-scale before decoding (Figure \ref{model}), so that the resulting density feature aligns better with the point head. Intra-scale, a \textbf{Spatial Enhancement} (SE) block refines the features of each scale by combining spatial and channel attention \cite{CAD}; inter-scale, inspired by \cite{asff,Augfpn}, a \textbf{Scale Weighting} (SW) module fuses features across scales with learnable per-location weights, balancing object information of different scales. Extensive experiments on text-guided benchmarks demonstrate that our method achieves state-of-the-art performance.

The contributions of this paper are summarized as follows:

\begin{itemize}
\item \textbf{Density Feature Coupling.} The point prediction head consumes density-head features, which inherits spatial context.
\item \textbf{Spacing-aware Matcher.} Spacing-aware matcher adapts one-to-one point matching to object spacing, improving robustness in sparse scenes.
\item \textbf{Feature Enhancer and Strong Results.} Feature enhancer refines density features for point head, which achieving state-of-the-art in text-guided benchmarks.
\end{itemize}

\section{Related Work}

\subsection{Open-World Object Counting}

Open-world object counting counts arbitrary categories from a category name \cite{CounTX}. Early methods condition density regression on CLIP text embeddings, such as CLIP-Count \cite{Clip-count} and CounTX \cite{CounTX}. VLCounter \cite{Vlcounter} and CountGD \cite{CountGD} advance text-conditioned counting with GroundingDINO-style architectures. Subsequent work employs a similar framework to address the existing issues \cite{PolaCount,PD-count,TPECount}. T2ICount \cite{t2icount} improves cross-modal understanding with Stable Diffusion model. However, most rely on density regression with limited instance-level confidence, and the GroundingDINO-style ones are capped by the number of decoder queries.

Another related text-guided task is referring expression counting, which counts instances matching a fine-grained textual description. GroundingREC \cite{GroundingREC} grounds the referring expression with GroundingDINO \cite{groundingdino} and counts the detected instances. CAD-GD \cite{CAD} injects contextual attribute density to improve attribute-aware counting. DCount \cite{dcount} decouples spatial perception from attribute discrimination.

\subsection{Supervised Forms in Object Counting}

Detection-based counting localizes instances as the count, providing explicit object extent with bounding boxes supervision. It is realized by unified detection and segmentation in GeCo \cite{GeCo}, by gradual query aggregation in GeCo2 \cite{GeCo2}. However, these methods potentially degrade in crowded scenes, where occlusion and overlap cause merged, or duplicated detections.

Density-based counting regresses a continuous density map whose integral is the count, and is robust to dense scenes and scale variation, as in DM-Count \cite{DM-Count} via optimal-transport distribution matching and FamNet \cite{learn2count} via class-agnostic density estimation. Yet density maps lack one-to-one instance correspondence and weakly constrain mass allocation, causing background leakage.

Point-based counting predicts a discrete set of instance points whose cardinality is the count, yielding one-to-one predictions with explicit locations and confidence \cite{PSC}. Points lack object extent and scale context, motivating combination with complementary representations. Two alternative supervision forms follow a different route: cardinality-based methods \cite{yolocount} and scalar-regression methods \cite{TransCrowd,WS-COC}. While they provide no reliable instance predictions, they remain useful in resource-constrained settings.

\subsection{Fusing Multiple Supervised Forms}

Most relevant are methods that fuse multiple counting forms. DualCount \cite{DualCount} couples density maps with instance points via per-instance mass conservation and center-of-mass alignment, yet these constraints act at the loss level and regularize the density map rather than strengthening point prediction. CAD-GD \cite{CAD} injects density features into detection queries through attention and query initialization. DAVE \cite{DAVE} adopts a detect-and-verify paradigm. None of these couples density and point prediction at the feature level. In contrast, we feed the density representation's learned spatial distribution directly into a point head.

\begin{figure*}[h]
  \centering
  \includegraphics[width=\linewidth]{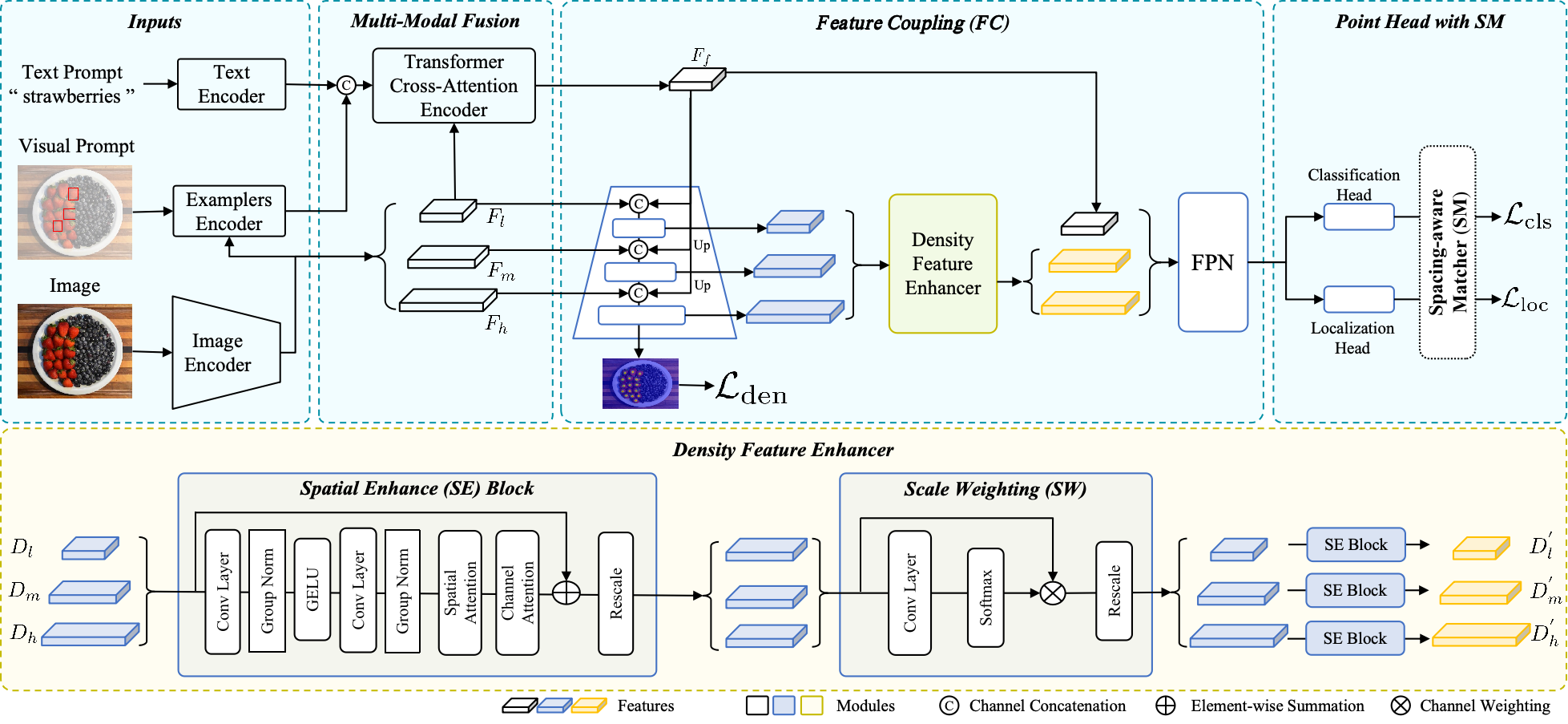}
  \caption{Overview of the proposed framework. Image and prompt encoders produce features which fused into $F_f$ by multi-modal fusion module. The density head generates density features and enhanced by Density Feature Enhancer. Then, the enhanced $D_{h}^{'}$ and $D_{m}^{'}$ are coupled with $F_f$ and fed into an FPN and a point head. A spacing-aware matcher assigns the predicted points to ground-truth points for supervision.}
  \label{model}
\end{figure*}

\section{Method}

\subsection{Problem Formulation and Overview}

Given an image $I\in\mathbb{R}^{H\times W\times 3}$ and a text query $t$ describing the target objects, and $m$ visual exemplars $\{e_i\}_{i=1}^{m}$ that mark reference instances of the target, PiPCount aims to predict the number $c$ of target instances. We adopt discrete instance points as the output form: the model predicts a set of counting points $\hat{\mathcal{P}}=\{\hat{p}_k\}$, and the count is its cardinality $\hat{c}=|\hat{\mathcal{P}}|$.

Figure \ref{model} shows the architecture of PiPCount. A frozen image encoder extracts multi-scale visual features $\{F_h,F_m,F_l\}$ from high to low resolution, and a frozen text encoder embeds $t$ into $e_t$. The visual exemplars $\mathcal{E}$ are encoded by examplers encoder module into an exemplar embedding $e_v$, capturing the reference appearance of the target. The lowest-scale visual feature is then fused with the text embedding and the exemplar embedding through a multi-modal encoder to obtain the fused feature $F_f$. The density head concatenates each visual feature with $F_f$ and progressively upsamples the result, producing a density map $\rho$ and, at each level, a density feature $D_i$. These density features are refined by a feature enhancer module and then coupled into the point path, where $F_f$ replaces the lowest-scale enhanced feature $D_l^{'}$. The resulting three-scale features are fused by an Feature Pyramid Network (FPN) \cite{FPN} and fed to the point head, which decodes a sparse set of candidate points. A spacing-aware matcher assigns these candidates to ground-truth points, and point loss is computed from the assignments. 

\subsection{Density Feature Coupling}
\label{sec:coupling}

The feature coupling module comprises three stages. First, a density head generates density features. Second, a density feature enhancer refines these features to balance cross-scale information. Finally, the enhanced features are coupled into the point prediction pipeline.

\subsubsection{Density Feature Generation}
\label{sec:density_gen}

The density head concatenates multi-scale visual feature $F_i$ with the fused feature $F_f$ along the channel dimension and progressively upsamples the concatenation, yielding a density map $\rho$ together with multi-scale density features $\mathcal{D}=\{D_h,D_m,D_l\}$ at increasing resolutions. The density features are encouraged to encode the spatial distribution of the target objects under density map supervision (Sec. \ref{sec:loss}). These features, rather than the density map itself, are the signal that we transfer to point head.

\subsubsection{Density Feature Enhancer}
\label{sec:feature_enhancer}

We propose a density feature enhancer (Figure \ref{model}) to mitigate the potential issues arising from density supervision. Regarding the background leakage discussed in DualCount \cite{DualCount}, we adopt a \textbf{Spatial Enhance (SE)} block to each scale, enhancing the distinctiveness between the foreground and background with spatial attention and channel attention \cite{CAD}. To handle the inconsistent responses of sparse large objects and dense small objects across feature scales \cite{asff,Augfpn}, we introduce a \textbf{Scale Weighting (SW)} module that aligns features of different scales to a common middle resolution and fuses them with learnable per-location weights (a 1×1 convolution followed by a softmax over scales). The weighted features are further refined by a SE block to each scale.

\subsubsection{Density-to-Point Feature Coupling}
\label{sec:density_point_coupling}

Then the enhanced density features ($D'_h$ and $D'_m$) and the fused feature $F_f$ are fed into an FPN, which adopting the principle: the low-resolution conditioned feature carries global text-aligned semantics while the higher-resolution features preserve fine spatial detail. The three features $\{D'_h, D'_m, F_f\}$ are fused by an FPN and fed to the point prediction head. Thus point decoding inherits both multi-modal semantics from $F_f$ and spatial context from the density features.

\subsection{Point Head With Spacing-aware Matcher}

The point head follows the dense point-prediction architecture of P2PNet \cite{p2pnet}: it consists of a classification head and a localization head applied at every location of a dense spatial grid. For each location $k$ with anchor $a_k$, the classification head outputs a foreground logit that yields the confidence $c_k$, and the localization head outputs a two-dimensional offset $\Delta_k$, producing the candidate point $\hat{p}_k=a_k+\Delta_k$.

To assign the predicted candidates to ground-truth points, we adopt a spacing-aware matcher. For each ground-truth point $p_j$, we estimate an instance spacing $s_j$ from the local spacing of the annotations, where $s_j$ is the euclidean distance from $p_j$ to its nearest other ground-truth point (the nearest-neighbor distance within the annotation set). Given a predict point $p_k$ with predicted class distribution $\mathcal{Y}_k$, the cost of matching $p_k$ to ground-truth point $p_j$ is:
\begin{equation} 
C_{kj} = \frac{\lVert p_k - p_j\rVert}{s_j}-\mathcal{Y}_k(y_j)
\end{equation} 
where $\mathcal{Y}_k(y_j)$ is the predicted probability of candidate $k$ for the ground-truth class $y_j$. The one-to-one matching minimizing the total cost is obtained with the hungarian algorithm over the cost matrix $C$. Dividing the distance by $s_j$ makes the geometric term spacing-relative: a fixed pixel offset is penalized more where annotations are densely spaced (small $s_j$) and less where they are sparse (large $s_j$), adapting the matcher to local object spacing.

\subsection{Training Objective and Inference}
\label{sec:loss}

The total loss is
\begin{equation}
\mathcal{L}=\mathcal{L}_{\mathrm{cls}}
+\lambda_{\mathrm{loc}}\mathcal{L}_{\mathrm{loc}}
+\mathcal{L}_{\mathrm{den}}.
\end{equation}

The point classification loss $\mathcal{L}_{\mathrm{cls}}$ is a weighted cross-entropy over the foreground or background candidates. Let $\mathcal{Y}_k$ denote the foreground probability of candidate $k$, $y_k$ its target label. Matched candidates are foreground ($y_k=1$); unmatched candidates are background ($y_k=0$):
\begin{equation}
\mathcal{L}_{\mathrm{cls}}
=-\frac{1}{N}\sum_{k}\Big[y_k\log \mathcal{Y}_k+(1-y_k)\log(1-\mathcal{Y}_k)\Big].
\end{equation}

The localization loss $\mathcal{L}_{\mathrm{loc}}$ supervises the locations of the matched points:
\begin{equation}
\mathcal{L}_{\mathrm{loc}}
=\frac{1}{|M|}\sum_{(k,j)\in M}\big\|\hat{p}_k-p_j\big\|_1,
\end{equation}
where $M$ is the set of matched candidate--ground-truth pairs produced by the spacing-aware matcher.

The density loss $\mathcal{L}_{\mathrm{den}}$ supervises the predicted density map against the ground-truth density map:
\begin{equation}
\mathcal{L}_{\mathrm{den}}
=\frac{1}{HW}\sum_{x}\big\|\hat{\rho}(x)-\rho(x)\big\|_2^2.
\end{equation}

At inference stage, the final count is the number of predicted points whose confidence exceeds a threshold $\tau$, $\hat{c}=|\{k:\mathcal{Y}_k>\tau\}|$.

\begin{table*}[h]
  \centering
  \setlength{\tabcolsep}{5pt}
  % \resizebox{\columnwidth}{!}{
  \begin{tabular}{lllclcccc}
    \toprule
    \multirow{3}{*}{Benchmark} & \multirow{3}{*}{Model} & \multirow{3}{*}{Venue} & \multirow{3}{*}{\shortstack{Prompt \\ Format}} &  \multirow{3}{*}{\shortstack{Supervised \\ Forms}} & \multicolumn{2}{c}{Validation Set} & \multicolumn{2}{c}{Test Set} \\
        \cmidrule(lr){6-7} \cmidrule(lr){8-9}
     & & & & & MAE$\downarrow$ & RMSE$\downarrow$ & MAE$\downarrow$ & RMSE$\downarrow$ \\
    \midrule	
    \multirow{8}{*}{FSCD-147} & DAVE \shortcite{DAVE} & CVPR'24 & Visual & Box \& Density & 9.75 & 40.30 & 10.45 & 74.51 \\
    & CGD-B \shortcite{CGD-B} & AAAI'26 & Visual & Box & - & - & 10.85 & 99.60 \\
    & GeCo \shortcite{GeCo} & NeurIPS'24 & Visual & Box & 9.52 & 43.00 & 7.91 & 54.28 \\ 
    & CountGD++ \shortcite{CountGDPP} & CVPR'26 & Visual & Box & - & - & 8.10 & \underline{35.40} \\
    & GeCo2 \shortcite{GeCo2} & AAAI'26 & Visual & Box & 9.40 & 33.28 & 7.64 & 39.39 \\
     \rowcolor{gray!20} \cellcolor{white} & Ours (density) & - & Visual  & Point \& Density & 7.76 & 33.08 & \underline{6.77} & 50.47\\
     \rowcolor{gray!20} \cellcolor{white} & Ours (points) & - & Visual & Point \& Density & \underline{6.17} & \underline{23.94} & 7.21 & 65.22\\
    % \midrule
    & CGD-B \shortcite{CGD-B} & AAAI'26 & Text & Box & - & - & 15.01 & 118.16 \\
    & CountGD++ \shortcite{CountGDPP} & CVPR'26 & Text & Box & - & - & 8.39 & \textbf{27.03} \\
     \rowcolor{gray!20} \cellcolor{white} & Ours (density) & - & Text  & Point \& Density & 8.70 & 40.42 & 8.33 & 91.78 \\
     \rowcolor{gray!20} \cellcolor{white} & Ours (points) & - & Text & Point \& Density & 7.60 & 40.36 & \textbf{6.46} & 85.82 \\
    \midrule
    \midrule
    % GeCo \shortcite{GeCo}& $\times$ & Box & 14.81 & 64.95 & 13.30 & 108.72 \\
    \multirow{17}{*}{FSC-147} & LOCA \shortcite{LOCA} & ICCV'23 & Visual & Density & 10.24 & 32.56 & 10.97 & 56.97 \\
    & DAVE \shortcite{DAVE} & CVPR'24 & Visual & Box \& Density & 8.91 & \underline{28.08} & 8.66 & \underline{32.36} \\
    % VQCounter \shortcite{vqcounter} & IJCAI'25 & Visual Exemplars & Point & \textbf{8.69} & 39.22 & \textbf{5.29} & 39.52 \\
     \rowcolor{gray!20} \cellcolor{white} & Ours (density) & - & Visual & Point \& Density & 8.54 & 35.96 & 7.18 & 50.48 \\
     \rowcolor{gray!20} \cellcolor{white} & Ours (points) & - & Visual & Point \& Density & \underline{6.69} & 33.41 & \underline{6.49} & 64.78 \\
    % \midrule
    % & ZSC \shortcite{zeroshot} & CVPR'23 & Text & Density & 26.93 & 88.63 & 22.09 & 115.17 \\
    % & CLIP-Count \shortcite{Clip-count} & ACMMM'23 & Text & Density & 18.79 & 61.18 & 17.78 & 106.62 \\
    % % LOCA \shortcite{LOCA} & & & 17.43 & 54.96 & 16.22 & 103.96 \\
    % & VLCounter \shortcite{Vlcounter} & AAAI'24 & Text & Density & 18.06 & 65.13 & 17.05 & 106.16 \\
    % & VA-Count \shortcite{VAcount} & ECCV'24 & Text & Density & 17.87 & 73.22 & 17.88 & 129.31 \\
    % PolaCount \shortcite{PolaCount} & NC'25 & Text & Density & 13.44 & 41.12 & 14.91 & 81.15 \\
    % PD-count \shortcite{PD-count} & ESWA'26 & Text & Density & 17.66 & 62.44 & 16.47 & 100.60 \\
    % TPECount \shortcite{TPECount} & EAAI'26 & Text & Density & 16.37 & 63.60 & 14.68 & 103.88 \\
    % & CounTX \shortcite{CounTX} & BMVC'23 & Text & Density & 15.88 & 106.29 & 17.10 & \textbf{65.61} \\
    & DAVE$_{prm}$ \shortcite{DAVE} & CVPR'24 & Text & Box \& Density & 15.48 & 52.57 & 14.90 & 103.42  \\
    & WS-COC \shortcite{WS-COC} & ICLR'26 & Text & Scalar & 14.77 & 54.24 & 13.91 & 97.28 \\
    & YOLO-Count \shortcite{yolocount} & ICCV'25 & Text & Cardinality Map & 15.43 & 58.36 & 14.80 & 96.14 \\
    & T2ICount \shortcite{t2icount} & CVPR'25 & Text & Density & 13.78 & 58.78 & 11.76 & 97.86\\
    & CountGD \shortcite{CountGD} & NeurIPS'24 & Text & Point & 12.14 & 47.51 & 12.98 & 98.35 \\
    & DualCount \shortcite{DualCount} & ECCV'26 & Text & Point \& Density & 11.21 & 42.77 & 11.32 & 97.16 \\
    & GroundingREC \shortcite{GroundingREC} & CVPR'24 & Text & Point & 10.06 & 58.62 & 10.12 & 107.19 \\
    & C-REX \shortcite{crex} & ECCV'26 & Text & Point & 9.42 & 54.74 & 10.04 & 102.35 \\
    & DCount \shortcite{dcount} & ACMMM'25 & Text & Point & 9.63 & 53.60 & 9.83 & 105.15 \\
    & CAD-GD \shortcite{CAD} & CVPR'25 & Text & Point \& Density & 9.30 & 40.96 & 10.35 &  86.88 \\
    & CountSE \shortcite{CountSE} & ICCV'25 & Text & Point & 8.51 & 54.93 & 7.84 & 82.99 \\
    % VQCounter \shortcite{vqcounter} & IJCAI'25 & Text & Point & 8.72 & 48.74 & \textbf{6.84} & 84.04 \\ 
    % TrueCount\cite{truecount} & 9.54 & 48.01 & 10.11 & 106.11 \\
    % W2-Net\cite{w2net} & 8.73 & 37.32 & 9.53 & 83.46 \\
    % \midrule
    % Count Anything \shortcite{count_anything} & arXiv'26 & Text & Point \& Box & 10.75 & 61.46 & 6.60 & 84.45 \\
     \rowcolor{gray!20} \cellcolor{white} & Ours (density) & - & Text & Point \& Density & 8.54 & \textbf{40.53} & 9.10 & 83.36 \\
     \rowcolor{gray!20} \cellcolor{white} & Ours (points) & - & Text & Point \& Density & \textbf{7.00} & 40.57 & \textbf{6.82} & \textbf{79.03} \\
    % \midrule
    % CountGD \shortcite{CountGD} & NeurIPS'24 & Visual \& Text & Point & 7.1 & 26.07 & 6.75 & 43.66 \\
    % \rowcolor{gray!20} Ours (density) & - & Visual \& Text  & Point \& Density & \\
    % \rowcolor{gray!20} Ours (points) & - & Visual \& Text & Point \& Density & \\
    \bottomrule
  \end{tabular}
  % }
 \caption{The performances of methods on two benchmarks. We report MAE and RMSE under different settings: few-shot (prompt with 3 visual examplers), and zero-shot (prompt with text). In each setting, the best results are highlighted in underline or bold.}
  \label{zeroshot}
\end{table*}

\section{Experiments}
\subsection{Dataset}

\textbf{FSC-147} \cite{learn2count} is a class-agnostic few-shot counting dataset spanning 147 classes. It contains 6,135 images with 7 to 3,731 objects each (56 on average), split into 3,659 training, 1,286 validation, and 1,190 test images with disjoint classes across splits; each image is paired with a category text description. \textbf{FSCD-147} \cite{fewshot} supplements the validation and test sets of FSC-147 with bounding-box annotations. Note that the bounding boxes in FSCD-147 were post-processed; consequently, its ground-truth object counts are not completely consistent with those of FSC-147.

\textbf{REC-8K} \cite{GroundingREC} is a large dataset created for the Referring Expression Counting (REC) task, consisting of 8011 images and 17122 Referring Expressions. This dataset covering areas such as crowd analysis, traffic monitoring, retail, and warehousing. The annotation of target objects in images adopts point annotation method, with an average of 2.13 referring expressions per image, covering various attribute types such as color, position, action, gender, etc.

\textbf{CARPK} \cite{carpark} is a dataset used for vehicle counting and localization tasks, containing 1448 images mainly from 4 parking lots, captured from an aerial view. The main feature of the CARPK dataset is that the number of vehicles in the images varies greatly, and the arrangement of vehicles is diverse, which makes the vehicle counting task challenging.

\subsection{Evaluation Metrics}
Following prior works \cite{GroundingREC,CAD}, we adopt Mean Absolute Error (MAE) and Root Mean Squared Error (RMSE) to measure the counting deviation:
\begin{equation}
    MAE = \frac{1}{N}\sum_{i=1}^{N} |\hat{c}_i - c_i|
\end{equation}
\begin{equation}
    RMSE = \sqrt{\frac{1}{N}\sum_{i=1}^{N} (\hat{c}_i - c_i)^2}
\end{equation}
% \begin{equation}

% \end{equation}
where $\hat{c}_i$ and $c_i$ are the predicted and ground-truth counts. All metrics are computed over the $N$ samples.

\subsection{Implementation Details}

Our framework adopts the pretrained image encoder, prompt encoders, and the cross-modal transformer encoder from SAM3 \cite{sam3}. Input images are resized to $1008\times1008$.

\textbf{Training.} The image and prompt encoders are frozen during training, while the cross-modal transformer encoder is fine-tuned with a learning rate of $1\times10^{-5}$ and all remaining modules with $1\times10^{-4}$. We use the AdamW optimizer \cite{Adamw} with a batch size of $8$ and train for $30$ epochs. For datasets without density-map annotations, we generate the ground-truth density maps by convolving the point annotations with a $3\times3$ gaussian kernel at a fixed resolution of $384\times384$. Standard data augmentation, including random flipping, color jittering, and cropping, is applied.

\textbf{Inference.} Following CAD-GD \cite{CAD}, we use fixed confidence thresholds for each benchmark. On REC-8K, the threshold $\tau$ is 0.55. On FSC-147 and FSCD-147, we set $\tau=0.4$. And $\tau$ is fixed at 0.23 for CARPK. All evaluation samples in a dataset share the same threshold.

\subsection{Comparison with state-of-the-art}
\subsubsection{Evaluation on FSC-147 and FSCD-147}

Table \ref{zeroshot} reports the evaluation results on FSC-147 and FSCD-147 under few-shot and zero-shot settings, covering methods with diverse supervision forms as well as our method with both density-map and point outputs. In terms of MAE and RMSE, zero-shot methods have been gradually narrowing the gap with few-shot methods. Across the table, point-based and box-based methods generally achieve lower MAE and RMSE than density-map methods, indicating that instance-level prediction is a more effective output form. Our method significantly outperforms other point-based methods. Compared with the box-based baseline \cite{CountGDPP}, PiPCount achieves a lower MAE but a substantially higher RMSE, likely due to a small number of high-density samples that disproportionately affect RMSE. The baseline's super-resolution and cropping strategies are beneficial for such scenes and can be adopted to narrow this gap. Further discussion is provided in supplementary material.

\begin{table}[h]
  \centering
  \setlength{\tabcolsep}{3pt}
%   \resizebox{\columnwidth}{!}{
  \begin{tabular}{llcc}
    \toprule
    \multirow{3}{*}{Model} & \multirow{3}{*}{\shortstack{Supervised\\ Forms}} & \multicolumn{2}{c}{Test Set} \\
        \cmidrule(lr){3-4} 
     & & MAE$\downarrow$ & RMSE$\downarrow$\\
    \midrule
    % VA-Count\cite{VAcount}  & 10.63 & 13.20 \\
    
    % \midrule
    % RCC \shortcite{RCC} & Density & 21.38 & 26.61 \\
    % LOCA \shortcite{LOCA} & Density & 16.84 & 19.72 \\
    CLIP-Count \shortcite{Clip-count} & Density & 11.96 & 16.61\\
     CounTX \shortcite{CounTX} & Density & 11.72 & 14.86 \\
     VA-Count \shortcite{VAcount} & Density & 10.63 & 13.20\\
     WS-COC \shortcite{WS-COC} & Scalar & 10.39 & 15.83 \\
    % CounTX \cite{CounTX} & 8.13 & 10.87 \\
    % TPECount \shortcite{TPECount} & Density & 9.52 & 11.64 \\
    T2ICount \shortcite{t2icount} & Density & 8.61 & 13.47 \\
    % PolaCount \shortcite{PolaCount} & Density & 8.20 & 10.51 \\
    % PD-count \shortcite{PD-count} & Density & 7.31 & 8.94 \\
    DualCount \shortcite{DualCount} & Point \& Density & 7.95 & 9.78 \\
    VLCounter \shortcite{Vlcounter}  & Density & 6.46 & 8.68 \\
    CountGD \shortcite{CountGD} & Point & 3.83 & 5.41 \\
    GroundingREC \shortcite{GroundingREC}  & Point & 7.91 & 10.18 \\
    % C-REX \shortcite{crex} & 4.21 & 6.12 \\
    CAD-GD \shortcite{CAD}  & Point \& Density & 3.29 & 4.56 \\
    DCount \shortcite{dcount}  & Point & 3.00 & 4.33 \\
    % W2-Net\cite{w2net} & 2.89 & 4.13 \\
    CountSE \shortcite{CountSE}  & Point & 2.79 & 4.20 \\
    % VQCounter \shortcite{vqcounter} & Point & 2.74 & 3.77 \\
    CountGD++ \shortcite{CountGDPP} & Box & 2.48 & 3.74 \\
    % \midrule
    % \midrule
    % Count Anything \shortcite{count_anything}  & Point \& Box & 3.13 & 4.20\\
    \rowcolor{gray!20} Ours (density) & Point \& Density & 4.97 & 7.21  \\
    % \rowcolor{gray!20} Ours (points) & Point \& Density & \textbf{2.43} & \textbf{3.62}   \\
    \rowcolor{gray!20} Ours (points) & Point \& Density & \textbf{2.25} & \textbf{3.31}   \\
    \bottomrule
    \end{tabular}
%   }
  \caption{The cross-dataset generalization on the CARPK. The prompt text is ``cars''.}
  \label{carpark}
\end{table}

\subsubsection{Evaluation on CARPK}
Cross-dataset generalization is additionally evaluated, consistent with \cite{CountGDPP}, by training on FSC-147 under the ZSC setting and testing on CARPK. As reported in Table \ref{carpark}, our point counter achieves the best metrics, outperforming the remaining baselines. This cross-dataset evaluation, where CARPK is not involved in training, demonstrates the strong cross-dataset generalization ability of our point-based counter.

\begin{table}[h]
    \centering
  \setlength{\tabcolsep}{3pt}
    % \resizebox{\columnwidth}{!}{
  \begin{tabular}{lcccc}
    \toprule
    % Model & Val MAE$\downarrow$ & Val RMSE$\downarrow$ & Test MAE$\downarrow$ & Test RMSE$\downarrow$\\
    \multirow{2}{*}{Model} & \multicolumn{2}{c}{Validation Set} & \multicolumn{2}{c}{Test Set} \\
       \cmidrule(lr){2-3} \cmidrule(lr){4-5}
        & MAE$\downarrow$ & RMSE$\downarrow$ & MAE$\downarrow$ & RMSE$\downarrow$ \\
    \midrule	
    % TFOC\cite{tfoc} & - & 16.08 & 31.61 & - & - & - & 17.27 & 32.68 & - & - & - \\
    ZSC \shortcite{zeroshot} & 12.96 & 26.74 & 13.00 & 29.07 \\
    CounTX \shortcite{CounTX} & 11.88 & 27.04 & 11.84 & 25.62 \\
    GroundingDINO \shortcite{groundingdino} & 9.03 & 21.98 & 8.88 & 21.95 \\
    GroundingREC \shortcite{GroundingREC} & 6.80 & 18.13 & 6.50 & 19.79 \\
    DCount \shortcite{dcount} &  5.24 & 15.47 & 5.45 & 18.61\\
    CAD-GD \shortcite{CAD} & 4.83 & 13.52 & 4.94 & 14.65 \\
    CAD-GD$\dagger$\shortcite{CAD} & 4.23 & 13.14 & 4.34 & 12.93 \\
    C-REX \shortcite{crex} & 4.00 & 14.49 & 4.20 & 16.76 \\
    % W2-Net \cite{w2net} & AAAI26 & 3.47 & 9.55 & 0.79 & 0.79 & 0.79 & 3.56 & 9.15 & 0.79 & 0.81 & 0.80 \\
    % \midrule
    % Count Anything & arXiv'26 & 4.78 & 16.41 & - & - & - & 4.66 & 16.40 & - & - & -  \\
    % \rowcolor{gray!20} Ours (density) & \textbf{3.76} & 13.43 & \textbf{3.42}  & \textbf{9.70} \\
    % \rowcolor{gray!20} Ours (points) & 3.77 & \textbf{13.12} & 3.67  &  11.50 \\
    \rowcolor{gray!20} Ours (density) & 3.66 & 13.53 & \textbf{3.41}  & \textbf{10.52} \\
    \rowcolor{gray!20} Ours (points) & \textbf{3.50} & \textbf{13.03} & 3.42  &  11.53 \\
    \bottomrule
  \end{tabular}
  % }
  \caption{Performance on the REC-8K. The optimal values are marked in bold. The results of C-REX employs a version based on GroundingDINO.}
  \label{rec8k}
\end{table}

\subsubsection{Evaluation on REC-8k}

PiPCount adopts point prediction as the primary counting result, which consistently outperforms prior methods across counting metrics in REC-8K (Table \ref{rec8k}). With respect to metrics on test set, density outputs demonstrate superior performance. However, whether they are consistent with the referring expression descriptions cannot be quantitatively assessed (e.g., via F1 scores). Due to space constraints in the paper, we detail an F1 criterion to measure the model's localization performance in the supplementary material.

\begin{figure*}
  \centering
  \includegraphics[width=\linewidth]{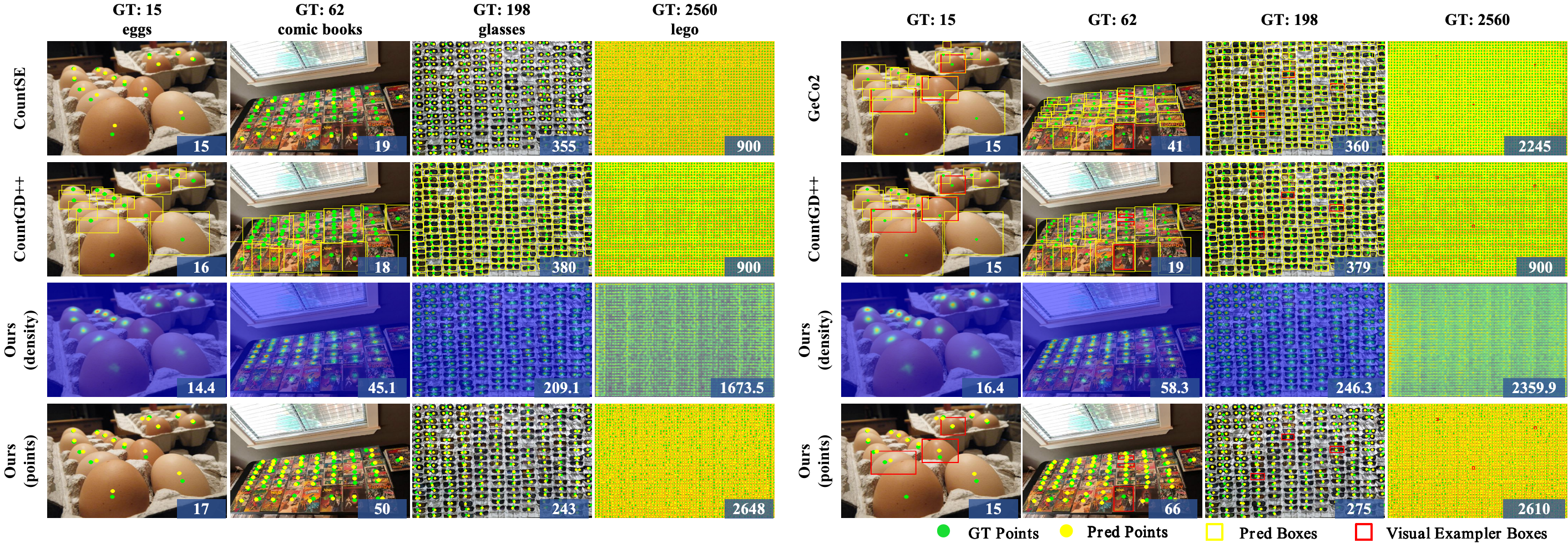}
  \caption{The qualitative comparison results under zero shot (left) and few shot setup (right). Prompts and ground truth (GT) are listed at the top of each sample, with the predicted value at the bottom. Annotations and predictions (Pred) are marked by green dots, yellow dots, and bounding boxes, respectively.}
  \label{qualitative}
\end{figure*}

\subsection{Qualitative Analysis}

\textbf{Qualitative Results on FSC-147.} Our point-prediction framework is \textit{stable multi-scale object localization}, and it supports a \textit{higher counting upper bound}. Figure \ref{qualitative} shows examples across diverse scenes. Counting remains stable for objects at varying scales (e.g., ``eggs'') but under-counts for those with ambiguous boundaries (e.g., ``comic books'' and ``glasses''). Density maps are more stable than other supervision forms in these cases, and our points inherit this property, outperforming CountSE \cite{CountSE} and CountGD++ \cite{CountGDPP}. Moreover, previous methods are capped by their fixed decoder queries (e.g., only 900 for the ``lego'' example), which can be relieved only by cropping and multi-pass merging. Our method instead uses a single inference whose upper bound scales with feature resolution.

\begin{figure}[t]
  \centering
  \includegraphics[width=\columnwidth]{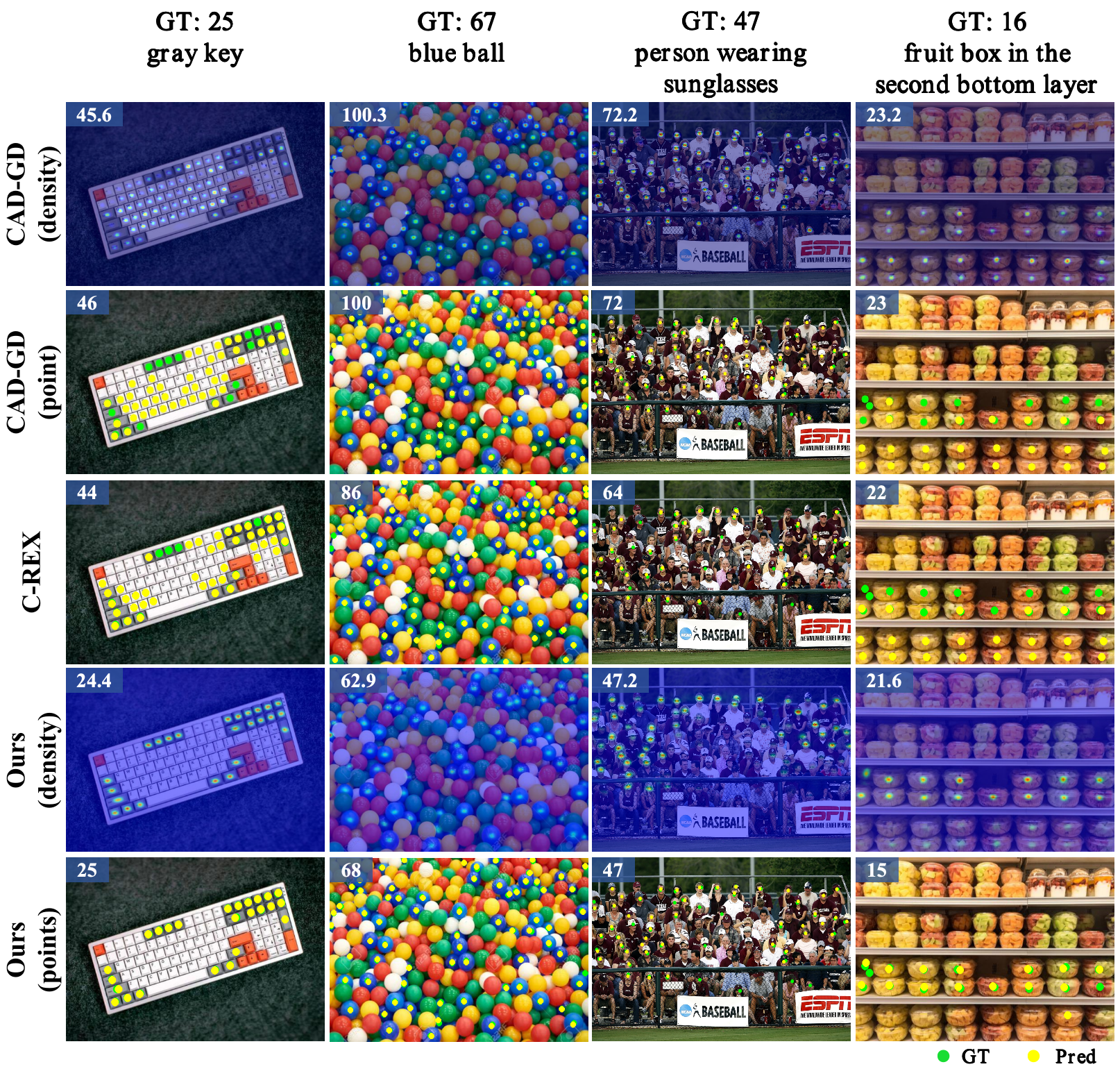}
  \caption{The qualitative comparison results on REC-8K.}
  \label{qualitative_rec8k}
\end{figure}

\textbf{Qualitative Results on REC-8K.} \textit{PiPCount demonstrates more stable comprehension capabilities when handling referring expressions.} As illustrated in Figure \ref{qualitative_rec8k}, this case involves direct attributes that are overly similar (e.g., light colors, gray, and white), where context-related referring expressions necessitate semantic reasoning. While previous methods tend to overcount, PiPCount demonstrates greater sensitivity to direct attributes. When reasoning for context-related referring expressions, PiPCount’s stable object localization clearly highlights its superior context awareness. 

% \begin{table}
%   \centering
%   \caption{Contributions of components in PiPCount. FC, RE, and SW denote Feature Coupling, the Refinement Module, and the Scale-Weighting Module, respectively. HM, SM denote Hungarian Matcher, Scale Aware Matcher respectively.}
%   \label{ablation}
%   \setlength{\tabcolsep}{3pt} 
%   \begin{tabular}{ccccccccc}
%     \toprule
%     \multirow{3}{*}{FC} & \multirow{3}{*}{RE} & \multirow{3}{*}{SW} & \multirow{3}{*}{HM} & \multirow{3}{*}{SM} & \multicolumn{2}{c}{Density} & \multicolumn{2}{c}{Points} \\
%         \cmidrule(lr){6-7} \cmidrule(lr){8-9}
%     & & & & & MAE$\downarrow$ & RMSE$\downarrow$ & MAE$\downarrow$ & RMSE$\downarrow$ \\
%     \midrule
%     $\times$ & $\times$ & $\times$ & $\times$ & $\times$ & 8.73 & 38.87 & - & - \\
%     $\times$ & $\times$ & $\times$ & $\checkmark$ & $\times$ & - & - & 21.72 & 83.08 \\
%     $\times$ & $\times$ & $\times$ & $\times$ & $\checkmark$ & - & - & 15.30 & 70.81 \\
%     \midrule
%     % $\times$ & $\times$ & $\times$ & $\times$ & $\checkmark$ & & & 15.30 & 70.81 \\
%     % \midrule
%     $\checkmark$ & $\times$ & $\times$ & $\times$ & $\checkmark$ & 10.43 & 49.49 & 10.32 & 54.07 \\
%     $\checkmark$ & $\checkmark$ & $\times$ & $\times$ & $\checkmark$ & 9.67 & 48.49 & 8.31 & 49.49 \\
%     $\checkmark$ & $\checkmark$ & $\checkmark$ & $\times$ & $\checkmark$ & 8.96 & 37.42 & 7.77 & 42.13\\
%     \bottomrule
% \end{tabular}
% \end{table}

\begin{table}
  \centering
  \setlength{\tabcolsep}{1.8pt} 
  \begin{tabular}{ccccccccccc}
    \toprule
    \multirow{3}{*}{No.} & \multirow{3}{*}{FC} & \multirow{3}{*}{SE} & \multirow{3}{*}{SW} & \multirow{3}{*}{$\mathcal{L}_{\mathrm{den}}$} & \multicolumn{2}{c}{\small{Matcher}} & \multicolumn{2}{c}{Density} & \multicolumn{2}{c}{Points} \\
        \cmidrule(lr){6-7} \cmidrule(lr){8-9} \cmidrule(lr){10-11}
    & & & & & HM & SM & MAE & RMSE & MAE & RMSE \\
    \midrule
    R1 & $\times$ & $\times$ & $\times$ & $\checkmark$ & $\times$ & $\times$ & 8.85 & 42.69 & - & - \\
    R2 & $\times$ & $\times$ & $\times$ & $\times$ & $\checkmark$ & $\times$ & - & - & 11.51 & 47.46 \\
    R3 & $\times$ & $\times$ & $\times$ & $\times$ & $\times$ & $\checkmark$ & - & - & 10.32 & 44.07 \\
    % \midrule
    R4 & $\times$ & $\times$ & $\times$ & $\checkmark$ & $\times$ & $\checkmark$ & 9.92 & 47.63 & 9.73 & 45.68\\
    % R5 & $\times$ & $\times$ & $\times$ & $\checkmark$ & $\checkmark$ & $\times$ & \\
    \midrule
    R5 & $\checkmark$ & $\times$ & $\times$ & $\checkmark$ & $\checkmark$ & $\times$ & 9.67 & 48.49 & 9.31 & 45.16 \\
    R6 & $\checkmark$ & $\times$ & $\times$ & $\checkmark$ & $\times$ & $\checkmark$ & 9.63 & 43.58 & 8.31 & 43.49 \\
    R7 & $\checkmark$ & $\checkmark$ & $\times$ & $\checkmark$ & $\times$ & $\checkmark$ & 9.10 & 37.35 & 7.48 & 41.15 \\
    % R8 & $\checkmark$ & $\checkmark$& $\checkmark$ & $\checkmark$ & $\checkmark$ & $\times$ & \\
    R8 & $\checkmark$ & $\checkmark$& $\checkmark$ & $\checkmark$ & $\times$ & $\checkmark$ & 8.54 & 40.53 & 7.00 & 40.57\\
    \bottomrule
\end{tabular}
\caption{Contributions of components in PiPCount. ``No.'' denotes the row identifier, e.g., R1, R2, and R3.}
  \label{ablation}
\end{table}

\subsection{Ablation Study}

% We ablate the components of the feature-enhancement path and the matcher on the validation set of FSC-147. Feature Coupling (FC) controls whether the density-derived features are injected into the point path: without FC, the three scales fed to the FPN are the fused feature $F_f$ together with the middle- and high-scale visual features $F_m$ and $F_h$. FC yields a \textbf{19.47\%} improvement in MAE based on point predictions, demonstrating the effectiveness of context within density features. The feature enhancer module (SE $\&$ SW) yields a \textbf{15.76\%} relative points MAE gain over the FC-only variant. We further vary the matcher between the HM and our SM, where SM substantially lowers the MAE.

Table \ref{ablation} reports the contributions of components on the FSC-147 validation set. In the upper block, which is trained \emph{without} Feature Coupling (FC), R1 trains the density head only (8.85 MAE); R2 and R3 train the point head only, where our matcher SM (10.32 MAE) already outperforms HM (11.51 MAE); and R4 trains both heads jointly (9.92/9.73 density/points MAE). In the lower block, FC injects the density features into the point path and therefore always activates the density loss $\mathcal{L}_{\mathrm{den}}$. Here R2, R3, R5, and R6 are the four variants in Figure \ref{motivate}: The $\mathcal{L}_{\mathrm{den}}$ with FC lowers points MAE from 11.51 to 9.31 under HM (R2$\to$R5) and from 10.32 to 8.31 under SM (R3$\to$R6), a \textbf{19.48\%} relative gain that confirms the value of the density context. Finally, R6$\to$R7$\to$R8 progressively enable the SE and SW modules, reducing points MAE from 8.31 to 7.48 to 7.00---a \textbf{15.76\%} total relative gain.

\subsection{Scale and Sparsity Robustness Analysis}

\begin{figure}[t]
  \centering
  \includegraphics[width=\columnwidth]{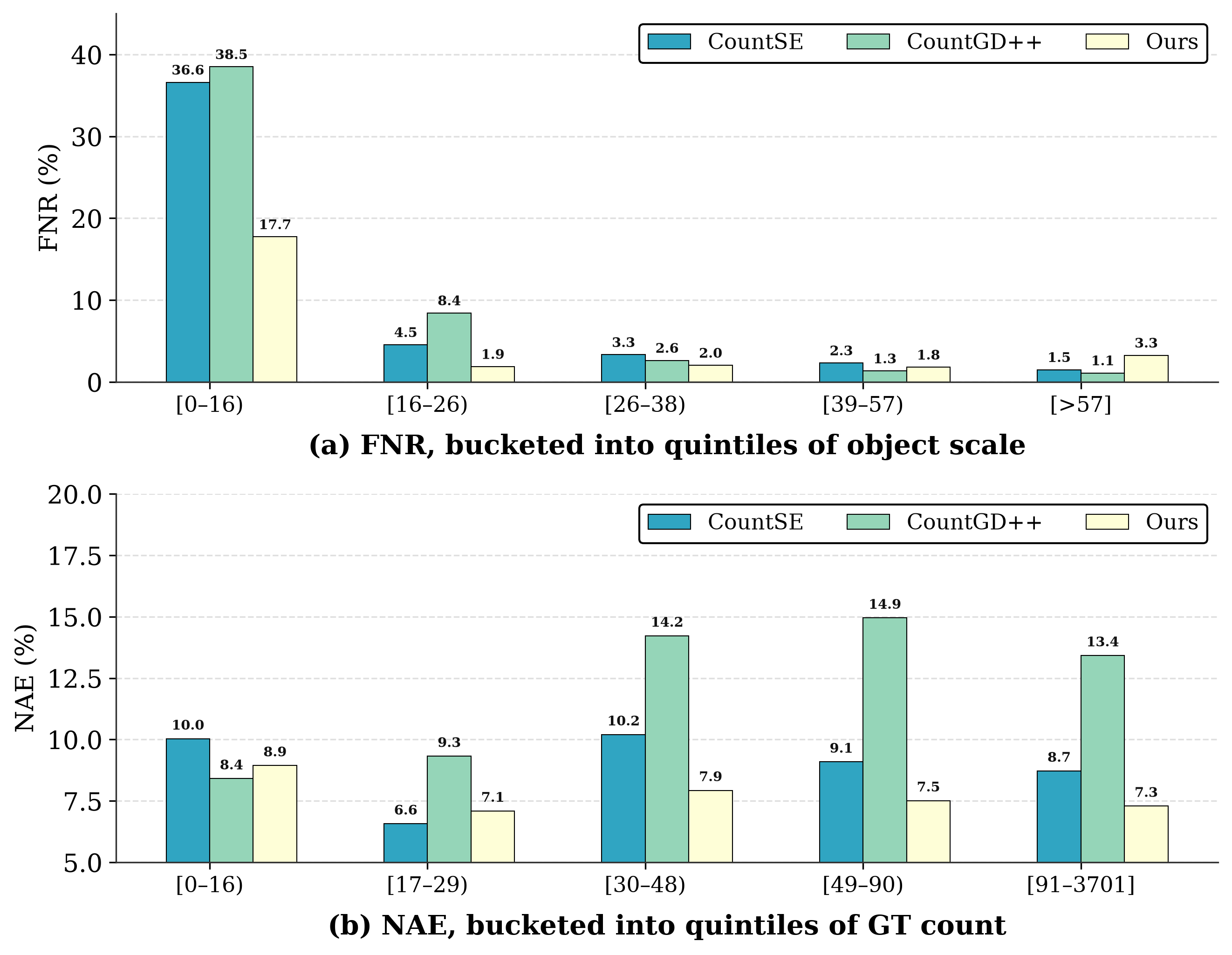}
  \caption{The comparison results of Scale and Sparsity Robustness on FSCD-147 test set.}
  \label{ab_scale_analysis}
\end{figure}

We further examine how counting performance varies across instance scale and scene density in Figure \ref{ab_scale_analysis}.

\textbf{Instance scale.} As shown in Figure \ref{ab_scale_analysis} (a), small instances ($[0-16]$) remain the dominant source of error for every method, indicating that very small objects are still a key challenge. As the instance scale grows, object boundaries become more distinct and all methods converge to strong performance, with the gaps among methods shrinking accordingly.

\textbf{Scene density.} Figure \ref{ab_scale_analysis} (b) reports performance as a function of scene density. Overall, the point-based methods (CountSE and ours) remain stable across the full density range, whereas the box-based CountGD++ exhibits a clear disadvantage in dense scenes. We attribute this to the brittleness of box regression when instances are tightly packed and heavily occluded: regressing full boxes requires disambiguating instance boundaries, while point prediction only needs to localize a single representative location per instance.

\section{Conclusion}

This paper introduces PiPCount, a pixel-level point counter with a complementary density-map-and-point scheme that addresses point-supervision limitations. Experiments show PiPCount's stability for counting objects across dense and sparse scenarios. And PiPCount outperforms existing point-based methods, while achieving results that are mutually competitive with box-based methods on counting metrics.

As our analysis experiments show, the false negative rate (FNR) is significantly higher for objects at scales below 16 px than for objects at larger scales, underscoring the difficulty of small-object recognition and challenging current baselines. Strategies such as super-resolution and multi-round inference on cropped images can partially alleviate this but require a trade-off between counting accuracy and inference cost.

\newpage
%% The file named.bst is a bibliography style file for BibTeX 0.99c
\bibliographystyle{named}
\bibliography{ijcai27}

\newpage

% \section*{\centering Supplementary Materials}
\begin{strip}
  \centering\huge\bfseries Supplementary Materials\par
  \vspace{1em}
\end{strip}

\section*{Introduction}
This supplementary material includes the following contents:
\begin{enumerate}
\item \hyperref[sec:f1]{Clarifications on F1 Results of REC-8K.}
  \item \hyperref[sec:scale]{Clarifications on Scale and Sparsity Analysis.}
  \item \hyperref[sec:lambda]{Analysis of Hyperparameter $\lambda_{\mathrm{loc}}$.}
  \item \hyperref[sec:memory]{Memory and Inference Speed.}
    \item \hyperref[sec:tau]{Additional Implementation Detail.}
  \item \hyperref[sec:quant]{Additional Quantitative Results.}
  \item \hyperref[sec:qual]{Additional Qualitative Results.}
  % \item \hyperref[sec:data]{Data (code and model weights).}
\end{enumerate}

\section*{Clarifications on F1 Results of REC-8K}\label{sec:f1}
\textbf{Evaluation Metrics.} To assess how well the model correctly identifies the target objects described by the referring expression, we treat each predicted point as a detection and compute classification-based metrics. A predicted point is considered a true positive (TP) if it matches a ground-truth point; otherwise it is a false positive (FP). Unmatched ground-truth points are false negatives (FN). Then:
\begin{equation}
    Precision = \frac{\text{TP}}{\text{TP}+\text{FP}},\quad
    Recall = \frac{\text{TP}}{\text{TP}+\text{FN}}
\end{equation}
\begin{equation}
    F1 = 2\cdot\frac{Precision\cdot Recall}{Precision+Recall}
\end{equation}
Higher precision (Prec), recall (Rec), and F1 signify accurate localization. 

\textbf{F1 Criterion.} Prior methods such as CAD-GD \cite{CAD} inherit the GroundingDINO architecture, which adopts point supervised training but predicts boxes, and compute Precision, Recall, and F1 from box information: a predicted point is matched to a ground-truth point as a true positive (TP) when their distance is within the median of the predicted box area. Since our method adopts the pure point-prediction form and outputs no boxes, this criterion is not directly applicable. We therefore follow AutoScale \cite{Autoscale} and determine true positives using a fixed pixel-radius distance $\beta$, where $\beta$ is defined in pixels at the image resolution. Matching is performed one-to-one: a predicted point is counted as a TP only if it is matched to a ground-truth point within a distance of $\beta$ pixels. This yields the two comparison schemes---the Box Area criterion and the Radius-$\beta$ criterion---reported in Table \ref{rec8k_f1}. As $\beta$ increases from 16 to 64 pixels, the matching criterion relaxes from strict to loose. Across these settings, our method is superior in F1 value: under the strict Radius-16 criterion, this indicates that our predicted points are more compact to GT points than other methods, while under the loose Radius-64 criterion, it further indicates that our method counts the targets within the localized regions more accurately.

\begin{table}[h]
    \centering
    \setlength{\tabcolsep}{1pt} 
  \begin{tabular}{llcccccc}
    \toprule
    % Model & Val MAE$\downarrow$ & Val RMSE$\downarrow$ & Test MAE$\downarrow$ & Test RMSE$\downarrow$\\
    \multirow{3}{*}{Criterion} & \multirow{3}{*}{Model} & \multicolumn{3}{c}{Validation Set} & \multicolumn{3}{c}{Test Set} \\
       \cmidrule(lr){3-5} \cmidrule(lr){6-8}
        & & Prec$\uparrow$ & Rec$\uparrow$ & F1$\uparrow$ & Prec$\uparrow$ & Rec$\uparrow$ & F1$\uparrow$ \\
    \midrule	
    \multirow{6}{*}{Box Area} & GroundingDINO & 0.56 & 0.76 & 0.65 & 0.59 & 0.76 & 0.66 \\
      & GroundingREC & 0.65 & 0.71 & 0.68 & 0.67 & 0.72 & 0.69 \\
      & DCount & 0.71 & 0.73 & 0.72 & 0.75 & 0.74 & 0.74 \\
      & CAD-GD & 0.74 & \textbf{0.76} & 0.75 & 0.75 & \textbf{0.77} & 0.76 \\
      & CAD-GD$\dagger$ & 0.76 & 0.70 & 0.73 & 0.77 & 0.71 & 0.74 \\
      & C-REX & \textbf{0.78} & \textbf{0.76} & \textbf{0.77} & \textbf{0.79} & \textbf{0.77} & \textbf{0.78}\\
    % W2-Net \cite{w2net} & AAAI26 & 3.47 & 9.55 & 0.79 & 0.79 & 0.79 & 3.56 & 9.15 & 0.79 & 0.81 & 0.80 \\
    \midrule
    \multirow{3}{*}{Radius-16} & CAD-GD & 0.66 & 0.66 & 0.66 & 0.71 & 0.69 & 0.70  \\
     & C-REX & 0.67 & 0.71 & 0.69 & 0.71 & 0.71 & 0.71\\
     \rowcolor{gray!20} \cellcolor{white} & Ours (points) & \textbf{0.76} & \textbf{0.73} & \textbf{0.75} & \textbf{0.77} & \textbf{0.75} & \textbf{0.76} \\ 
     \midrule
    \multirow{3}{*}{Radius-32} & CAD-GD & 0.71 & 0.71 & 0.71 & 0.75 & 0.72 & 0.73 \\
     & C-REX & 0.71 & 0.75 & 0.73 & 0.74 & 0.74 & 0.74 \\
    \rowcolor{gray!20} \cellcolor{white} & Ours (points) & \textbf{0.80} & \textbf{0.77} & \textbf{0.78} & \textbf{0.81} & \textbf{0.79} & \textbf{0.80} \\ 
    \midrule
    \multirow{3}{*}{Radius-64} & CAD-GD & 0.75 & 0.75 & 0.75 & 0.78 & 0.75 & 0.77 \\
     & C-REX & 0.74 & 0.78 & 0.76 & 0.77 & 0.77 & 0.77\\
     \rowcolor{gray!20} \cellcolor{white} & Ours (points) & \textbf{0.82} & \textbf{0.80} & \textbf{0.81} & \textbf{0.83} & \textbf{0.81} & \textbf{0.82} \\
    \bottomrule
  \end{tabular}
    \caption{Localization Performance on the REC-8K.}
  \label{rec8k_f1}
\end{table}

\section*{Clarifications on Scale and Sparsity Analysis}\label{sec:scale}

\textbf{Evaluation Metrics.} We assess instance-level matching with the False Negative Rate (FNR) and image-level counting with the Normalized Absolute Error (NAE). The FNR is the fraction of ground-truth instances that are not matched by any prediction,
\begin{equation}
    \mathrm{FNR} = \frac{\mathrm{FN}}{\mathrm{TP}+\mathrm{FN}},
\end{equation}
where a ground-truth instance is counted as a true positive (TP) if a predicted point falls inside its bounding box, and as a false negative (FN) otherwise. The matching is one-to-one: each instance is associated with the closest prediction inside its box, and each prediction is used at most once. The NAE is the mean per-image relative counting error:
\begin{equation}
    \mathrm{NAE}=\frac{1}{N}\sum_{i=1}^{N} \frac{|\hat{c}_i-c_i|}{c_i},
\end{equation}
where $c_i$ and $\hat{c}_i$ denote the ground-truth and predicted counts of the $i$-th image, and $N$ is the number of images.

\textbf{Bucketing Method.} All analyses are conducted on the FSCD-147 test set, which provides per-instance bounding-box annotations. We define the scale of an object as $s=\sqrt{wh}$, the geometric mean of its bounding-box width $w$ and height $h$, measured in pixels. We adopt equal-frequency (quantile) bucketing to keep every bucket comparably populated: instances are sorted by their scale $s$ and partitioned into five quintiles, and images are sorted by their ground-truth count and likewise partitioned into five quintiles of sparsity. Reporting FNR and NAE within each bucket reveals how matching and counting accuracy degrade as objects grow larger and as scenes become denser. 

% \begin{table*}
%   \centering
%   \setlength{\tabcolsep}{18pt} 
%   % \resizebox{\columnwidth}{!}{
%   \begin{tabular}{lccccc}
%     \toprule
%     Model & Params & FLOPs & Memory (GB) & Latency (ms) & MAE \\
%     \midrule
%     GeCo2 \shortcite{GeCo2} & 79.36 & 0 & 4.98 & 111.58 & 7.18 \\
%     % Count Anything$*$ \shortcite{count_anything} & 848.62M & 5.44T & 6.53 & 122.11 & -  \\
%     T2ICount \shortcite{t2icount} & 1065.65 & 1.04T & 5.01 & 70.48 & 11.76 \\
%     C-REX \shortcite{crex} & 233.17 & 1.31T & 1.65 & 158.26 & 10.04 \\
%     CountSE \shortcite{CountSE} & 233.36 & 0.82T & 1.37 & 1067.26 & 7.84 \\
%     CountGD++ \shortcite{CountGDPP} & 233.36 & 1.27T & 1.41 & 171.70 & 8.39\\
%     \rowcolor{gray!20} Ours & 854.05 & 6.38T & 4.76 & 167.30 & 6.82 \\
%     \bottomrule
% \end{tabular}
% % }
% \caption{Model complexity. The test machine uses an server with Nvidia A100 GPU.}
%   \label{complexity}
% \end{table*}

\begin{table}
  \centering
  \setlength{\tabcolsep}{24pt} 
  \begin{tabular}{lcc}
    \toprule
    \multirow{3}{*}{$\lambda_{\mathrm{loc}}$} & \multicolumn{2}{c}{Points} \\
        \cmidrule(lr){2-3}
    & MAE$\downarrow$ & RMSE$\downarrow$ \\
    \midrule
    
    0.2 &  12.69 & 59.92 \\
    0.02 & 10.16 & 45.95 \\
    0.002 & 8.14 & 43.58\\
    \rowcolor{gray!20} 0.0002 & 7.00 & 40.57\\
    0.00002 & 7.32 & 44.17\\
    \bottomrule
\end{tabular}
\caption{Analysis on $\lambda_{\mathrm{loc}}$ under ZSC setup.}
  \label{ablation_loc_loss}
\end{table}

\begin{table}
  \centering
  \setlength{\tabcolsep}{3pt} 
  % \resizebox{\columnwidth}{!}{
  \begin{tabular}{lccc}
    \toprule
    Model & Memory (GB) & Latency (ms) & MAE \\
    \midrule
    GeCo2 \shortcite{GeCo2} & 4.98 & 111.58 & 7.18 \\
    \midrule
    % Count Anything$*$ \shortcite{count_anything} & 848.62M & 5.44T & 6.53 & 122.11 & -  \\
    T2ICount \shortcite{t2icount} & 5.01 & 70.48 & 11.76 \\
    C-REX \shortcite{crex} & 1.65 & 158.26 & 10.04 \\
    CountSE \shortcite{CountSE} & 1.37 & 1067.26 & 7.84 \\
    CountGD++ \shortcite{CountGDPP} & 1.41 & 171.70 & 8.39\\
    \rowcolor{gray!20} Ours & 4.76 & 167.30 & 6.82 \\
    \bottomrule
\end{tabular}
% }
\caption{Memory and inference speed. The test machine uses an server with NVIDIA A100 GPU.}
  \label{complexity}
\end{table}

\section*{Memory and Inference Speed}\label{sec:memory}

% Our model offers the advantages of both high precision and low latency. We compare the model complexity of our method with state-of-the-art methods on the same device. Table \ref{complexity} reports Params, FLOPs, GPU, Latency (ms), Memory (GB), and the MAE on the FSC-147 test set, so as to weigh performance against computational cost. As shown in Table \ref{complexity}, prior state-of-the-art methods are all built on different pretrain models and exhibit different Params, FLOPs, and Memory. In terms of latency, however, our model is on par with CountSE and CountGD++. Moreover, in extremely dense scenes where the object count exceeds the 900-query limit, prior methods require multiple inference passes, whereas our method needs only a single inference, thereby achieving better counting performance together with a latency advantage.

Our model achieves a favorable trade-off between high accuracy and inference latency. Table \ref{complexity} reports Latency (ms), Memory (GB), and the MAE on the FSC-147 test set, so as to weigh performance against computational cost. As shown in Table \ref{complexity}, prior state-of-the-art methods exhibit different memory cost. In terms of latency, however, our model is on par with CountSE and CountGD++. Moreover, in extremely dense scenes where the object count exceeds the 900-query limit, prior methods require multiple inference passes, whereas our method needs only a single inference, thereby achieving better counting performance together with a latency advantage.

\section*{Analysis of Hyperparameter $\lambda_{\mathrm{loc}}$}\label{sec:lambda}

The hyperparameter $\lambda_{\mathrm{loc}}$ balances the point-localization loss against the foreground/background classification loss. We set $\lambda_{\mathrm{loc}}=0.0002$ in all experiments and, taking this value as the base, sweep it by factors of $10$, reporting the MAE and RMSE on the FSC-147 validation set in Table \ref{ablation_loc_loss}. As $\lambda_{\mathrm{loc}}$ increases, the performance degrades. Around $0.0002$, however, the model is insensitive to changes of this value, with the metrics only fluctuating slightly.

\begin{table}
  \centering
  \setlength{\tabcolsep}{1.0pt} 
  \begin{tabular}{lccccccccc}
    \toprule
    $\tau$ & 0.1 & 0.2 & 0.3 & 0.4 & 0.5 & 0.6 & 0.7 & 0.8 & 0.9 \\
    \midrule
    FSC-147 & 24.82 & 12.17 & 8.18 & 7.00 & 7.49 & 8.63 & 10.07 & 12.03 & 15.16 \\
    % REC-8k & 9.75 & 6.69 & 5.20 & 4.34 & 3.90 & 3.77 & 3.91 & 4.43 & 5.99 \\
    REC-8k & 7.83 & 5.48 & 4.37 & 3.73 & 3.50 & 3.55 & 3.79 & 4.32 & 5.48\\
    \midrule
    CARPK & 3.02 & 2.29 & 2.44 & 3.00 & 3.81 & 4.66 & 5.77 & 7.39 & 10.01 \\
    \bottomrule
\end{tabular}
\caption{Comparison of MAE metrics at different thresholds.}
  \label{ablation_tau}
\end{table}

\section*{Additional Implementation Detail}\label{sec:tau}
\textbf{Threshold $\tau$.} A threshold of around 0.5 is recommended, whereas a lower threshold is advisable for cross-dataset validation. As shown in Table \ref{ablation_tau}, the counting error (MAE) is stable to this choice over a range: sweeping $\tau$ over $\{0.4,0.5,0.6\}$ on benchmarks. In cross-dataset generalization experiments (CARPK and ShanghaiTech), the threshold $\tau$ is fixed at 0.23, which is identical to the box threshold value of CountGD++.

\begin{table}[h]
  \centering
  \setlength{\tabcolsep}{2pt}
  % \resizebox{\columnwidth}{!}{
  \begin{tabular}{llccc}
    \toprule
    \multirow{3}{*}{Benchmark} & \multirow{3}{*}{Model} & \multirow{3}{*}{\shortstack{Prompt\\ Format}} & \multicolumn{2}{c}{Test Set} \\
        \cmidrule(lr){4-5}
     & & & MAE$\downarrow$ & RMSE$\downarrow$ \\
    \midrule	
    \multirow{11}{*}{FSCD-147} & CGD-B & Visual & 10.85 & 99.60 \\
    & CountGD++ & Visual & 8.10 & \underline{35.40} \\
    \rowcolor{gray!20} \cellcolor{white} & Ours (density) & Visual & \underline{6.77} & 50.47\\
     \rowcolor{gray!20} \cellcolor{white} & Ours (points) & Visual & 7.21 & 65.22\\
    & CGD-B & Text & 15.01 & 118.16 \\
    & CountGD++ & Text & 8.39 & \underline{27.03} \\
    \rowcolor{gray!20} \cellcolor{white} & Ours (density) & Text & 8.33 & 91.78 \\
     \rowcolor{gray!20} \cellcolor{white} & Ours (points) & Text & \underline{6.46} & 85.82 \\
    & CGD-B & Visual \& Text & 10.29 & 96.33 \\
    & CountGD++ & Visual \& Text & 7.95 & \textbf{29.24} \\
    \rowcolor{gray!20} \cellcolor{white} & Ours (density) & Visual \& Text & 7.81 & 71.44\\
    \rowcolor{gray!20} \cellcolor{white} & Ours (points) & Visual \& Text & \textbf{6.54} & 65.42\\
    \midrule
    \multirow{7}{*}{FSC-147} & CountGD & Visual & 8.31 & 91.05 \\
    \rowcolor{gray!20} \cellcolor{white} & Ours (density) & Visual & 7.18 & \underline{50.48} \\
    \rowcolor{gray!20} \cellcolor{white} & Ours (points) & Visual & \underline{6.49} & 64.78 \\
    & CountGD & Text & 12.98 & 98.35 \\
    \rowcolor{gray!20} \cellcolor{white} & Ours (density) & Text & 9.10 & 83.36 \\
    \rowcolor{gray!20} \cellcolor{white} & Ours (points) & Text & \underline{6.82} & \underline{79.03} \\
    & CountGD & Visual \& Text & \textbf{5.74} & \textbf{24.09} \\
    \rowcolor{gray!20} \cellcolor{white} & Ours (density) & Visual \& Text & 8.04 & 71.49\\
    \rowcolor{gray!20} \cellcolor{white} & Ours (points) & Visual \& Text & 6.09 & 65.06\\
    \bottomrule
  \end{tabular}
  % }
 \caption{The performances of methods under multi-prompt settings.}
  \label{multi_prompt}
\end{table}

\begin{table}[h]
    \centering
  \setlength{\tabcolsep}{4pt}
    % \resizebox{\columnwidth}{!}{
  \begin{tabular}{lcccc}
    \toprule
    % Model & Val MAE$\downarrow$ & Val RMSE$\downarrow$ & Test MAE$\downarrow$ & Test RMSE$\downarrow$\\
    \multirow{3}{*}{Model} & \multicolumn{2}{c}{Part A} & \multicolumn{2}{c}{Part B} \\
       \cmidrule(lr){2-3} \cmidrule(lr){4-5}
        & MAE$\downarrow$ & RMSE$\downarrow$ & MAE$\downarrow$ & RMSE$\downarrow$ \\
    \midrule	
    CountSE \shortcite{CountSE}  &  129.7 & 258.3 & - & - \\
    CountGD++ \shortcite{CountGDPP} &  116.0 & 234.0 & 28.0 & 50.0 \\
    \rowcolor{gray!20} Ours (density) &  123.70 & 237.80 & 32.96 & 60.36 \\
    % \rowcolor{gray!20} Ours (points) &  \textbf{96.80} & \textbf{192.92} &  \textbf{25.29} & \textbf{47.31}  \\
    \rowcolor{gray!20} Ours (points) &  \textbf{84.82} & \textbf{166.91} &  \textbf{21.51} & \textbf{38.16}  \\
    \bottomrule
  \end{tabular}
  % }
  \caption{Counting results on Part A and B of the ShanghaiTech crowd counting dataset. The prompt text is ``human''.}
  \label{ShanghaiTech}
\end{table}

\section*{Additional Quantitative Results}\label{sec:quant}

\begin{figure*}[h]
  \centering
  \includegraphics[width=\linewidth]{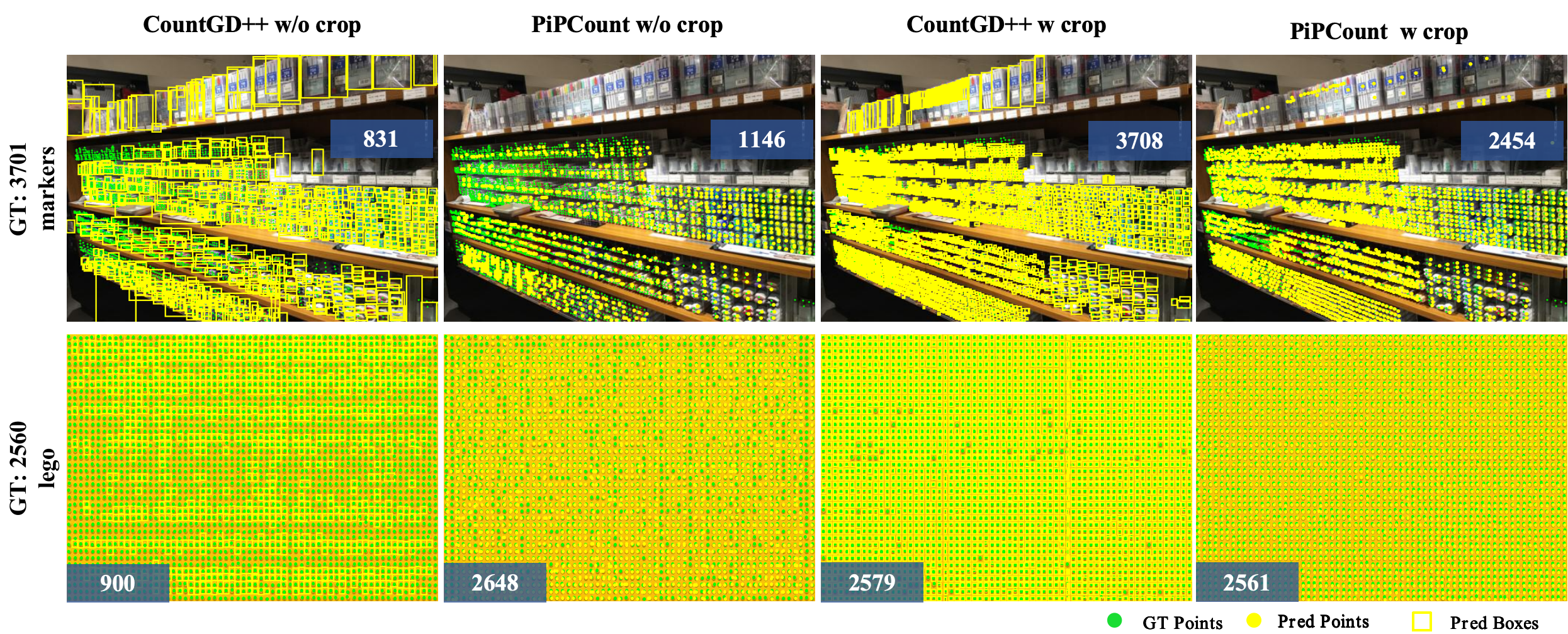}
  \caption{The qualitative results of high density samples. The use or non-use of the crop strategy is indicated by ``w'' and ``w/o,'' respectively.}
  \label{high_den}
\end{figure*}

\textbf{Multi-prompt Setting.} Our method supports both visual exemplars and text descriptions as prompts, allowing the model to be queried through either modality. Table \ref{multi_prompt} reports the results under three prompt configurations. When the model is trained and evaluated with a single prompt modality---either visual or text---our method already attains the best MAE among all compared approaches, which confirms that each modality alone provides sufficiently informative signals for accurate counting. When both modalities are supplied jointly during training, however, our method does not outperform the corresponding single-modality training settings on either MAE or RMSE in isolation; instead, it strikes a trade-off between the two metrics and yields a balanced compromise relative to single-modality training. During training under multi-prompt setting, we follow the same strategy as CountGD++ \cite{CountGDPP}: while ensuring that at least one prompt is always present, we randomly drop either text or visual example prompts. This allows the model to be exposed to single text prompts, single visual example prompts, and combinations of both modalities. During validation, the prompt is fixed as a combination of both modalities.

\textbf{ShanghaiTech \cite{shanghaitech}.} To further verify robustness in dense scenes, we evaluate models trained on FSC-147 on the ShanghaiTech Part A and Part B test sets. As shown in Table \ref{ShanghaiTech}, our method outperforms both CountSE and CountGD++ on the two parts, confirming the advantage of our point counter in dense scenes. By contrast, our density-map prediction is clearly inferior to the point prediction head, and this gap is consistent with the relative performance on CARPK, highlighting the limited cross-dataset generalization ability of density maps.

\begin{table}[t]
  \centering
  \setlength{\tabcolsep}{6pt}
  % \resizebox{\columnwidth}{!}{
  \begin{tabular}{lcccl}
    \toprule
    \multirow{3}{*}{Model} & \multirow{3}{*}{\shortstack{Prompt \\ Format}} & \multirow{3}{*}{Crop} & \multicolumn{2}{c}{Test Set} \\
        \cmidrule(lr){4-5}
      & & & MAE$\downarrow$ & RMSE$\downarrow$ \\
    \midrule	
    CountGD++ & Visual & $\times$ & 9.90 & 98.76\\
    \rowcolor{gray!20} Ours (density) & Visual  & $\times$ & \underline{6.77} & \underline{50.47}\\
     \rowcolor{gray!20} Ours (points) & Visual & $\times$ & 7.21 & 65.22\\
     CountGD++  & Text & $\times$ & 12.08 & 99.21\\
     \rowcolor{gray!20} Ours (density) & Text  & $\times$ & 8.33 & 91.78 \\
     \rowcolor{gray!20} Ours (points) & Text & $\times$ & \textbf{6.46} & \textbf{85.82} \\
     % CountGD++ & Visual \& Text & $\times$ &  \\
     % \rowcolor{gray!20} Ours (density) & Visual \& Text  & $\times$ & 7.81 & 71.44 \\
     % \rowcolor{gray!20} Ours (points) & Visual \& Text & $\times$ & 6.54 & 65.42 \\
     \midrule
    CountGD++ & Visual & $\checkmark$ & 8.10 & \underline{35.40}{\tiny {\color{red} $\downarrow$ 64.2\%}} \\
     \rowcolor{gray!20} Ours (density) & Visual  & $\checkmark$ & 6.53 & 38.09{\tiny {\color{red} $\downarrow$ 24.5\%}}\\
     \rowcolor{gray!20} Ours (points) & Visual & $\checkmark$ & \underline{6.38} & 37.63{\tiny {\color{red} $\downarrow$ 42.3\%}} \\
    % \midrule
    CountGD++  & Text & $\checkmark$ & 8.39 & 27.03{\tiny {\color{red} $\downarrow$ 72.8\%}} \\
     \rowcolor{gray!20} Ours (density) & Text  & $\checkmark$ & 5.43 & \textbf{19.33}{\tiny {\color{red} $\downarrow$ 78.9\%}} \\
     \rowcolor{gray!20} Ours (points) & Text & $\checkmark$ & \textbf{5.02} & 37.70{\tiny {\color{red} $\downarrow$ 56.1\%}} \\

     % CountGD++ & Visual \& Text & $\checkmark$ & 7.95 & 29.24 \\
     % \rowcolor{gray!20} Ours (density) & Visual \& Text  & $\checkmark$ &  \\
     % \rowcolor{gray!20} Ours (points) & Visual \& Text & $\checkmark$ &  \\
    \bottomrule
  \end{tabular}
  % }
 \caption{The performances of methods with super-resolution and crop strategies (Crop) on FSCD-147. The gain in RMSE is indicated in red text.}
  \label{high_density}
\end{table}

\section*{Additional Qualitative Results}\label{sec:qual}

\textbf{High-Density Samples.} The high density samples significantly influences the RMSE metric of counting methods. Figure \ref{high_den} illustrates two highly dense samples where the current model exhibits large prediction errors due to the presence of extremely small objects. The small objects in the original image are highly blurred. Previous method \cite{CountGDPP} addressed this by employing super-resolution and cropping strategies. Our method follows the same strategy as CountGD++: we load the same super-resolution image tiles with identical splits for inference and then merge the resulting predictions. As shown in Table \ref{high_density}, these approaches (labeled ``w crop'') lead to substantial improvements in counting metric. Although our method does not achieve the best RMSE (point-based) with Crop strategy, the RMSE gap between our method and CountGD++ is substantially reduced. The results in Table \ref{high_density} further support the necessity of a higher counting limit and the need for more accurate small-object recognition, addressing these two issues leads to a significant reduction in RMSE.

\begin{figure}[t]
  \centering
  \includegraphics[width=\linewidth]{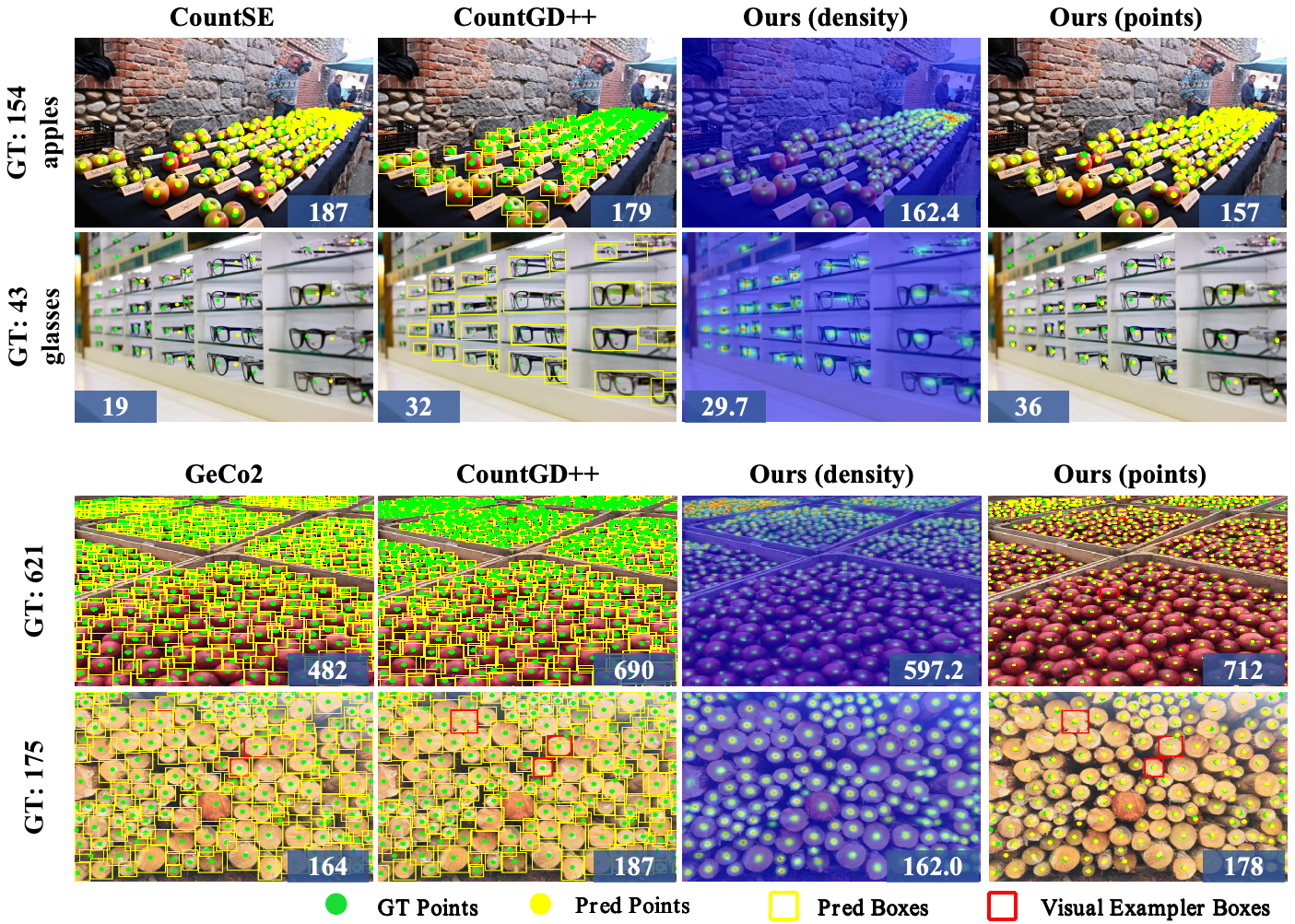}
  \caption{The qualitative results of samples with diverse scales.}
  \label{diverse_scale}
\end{figure}

\textbf{Samples with Diverse Scales.} A robust counter requires the model to achieve consistent discrimination of objects of varying sizes within an image. The quantitative analysis in Figure \ref{motivate} identifies the issues related to large and sparse objects that our method addresses. Small objects, characterized by indistinct boundaries and subtle features, are extremely difficult to identify. Large objects, on the other hand, may differ so significantly in scale from other objects that the model assigns them a very low prediction confidence, causing them to be misclassified as background. Figure \ref{diverse_scale} illustrates such scenarios and demonstrates the stability of both the baseline method and our proposed approach in these contexts.

\begin{figure}[t]
  \centering
  \includegraphics[width=\columnwidth]{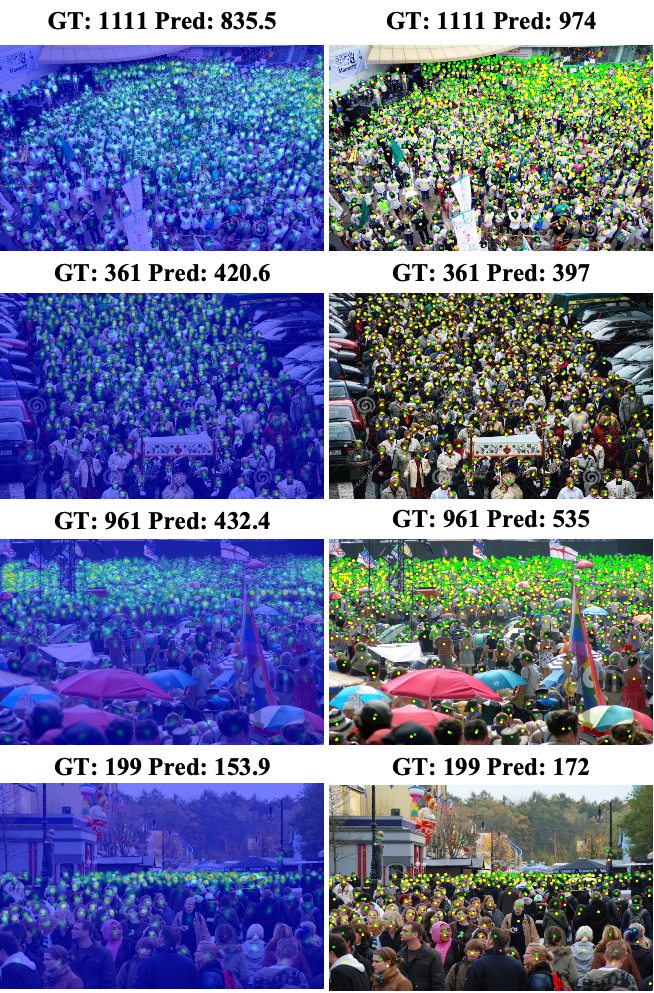}
  \caption{The qualitative results of PiPCount in ShanghaiTech.}
  \label{shangtech}
\end{figure}

\textbf{Qualitative Results on ShanghaiTech.} Point-based prediction offers advantages over density maps in dense scenes, and Figure \ref{shangtech} shows that point prediction yields fewer counting errors. The results also demonstrate the cross-domain generalization of PiPCount and its ability to adapt to new scenes.

\begin{figure*}[t]
  \centering
  \includegraphics[width=0.85\linewidth]{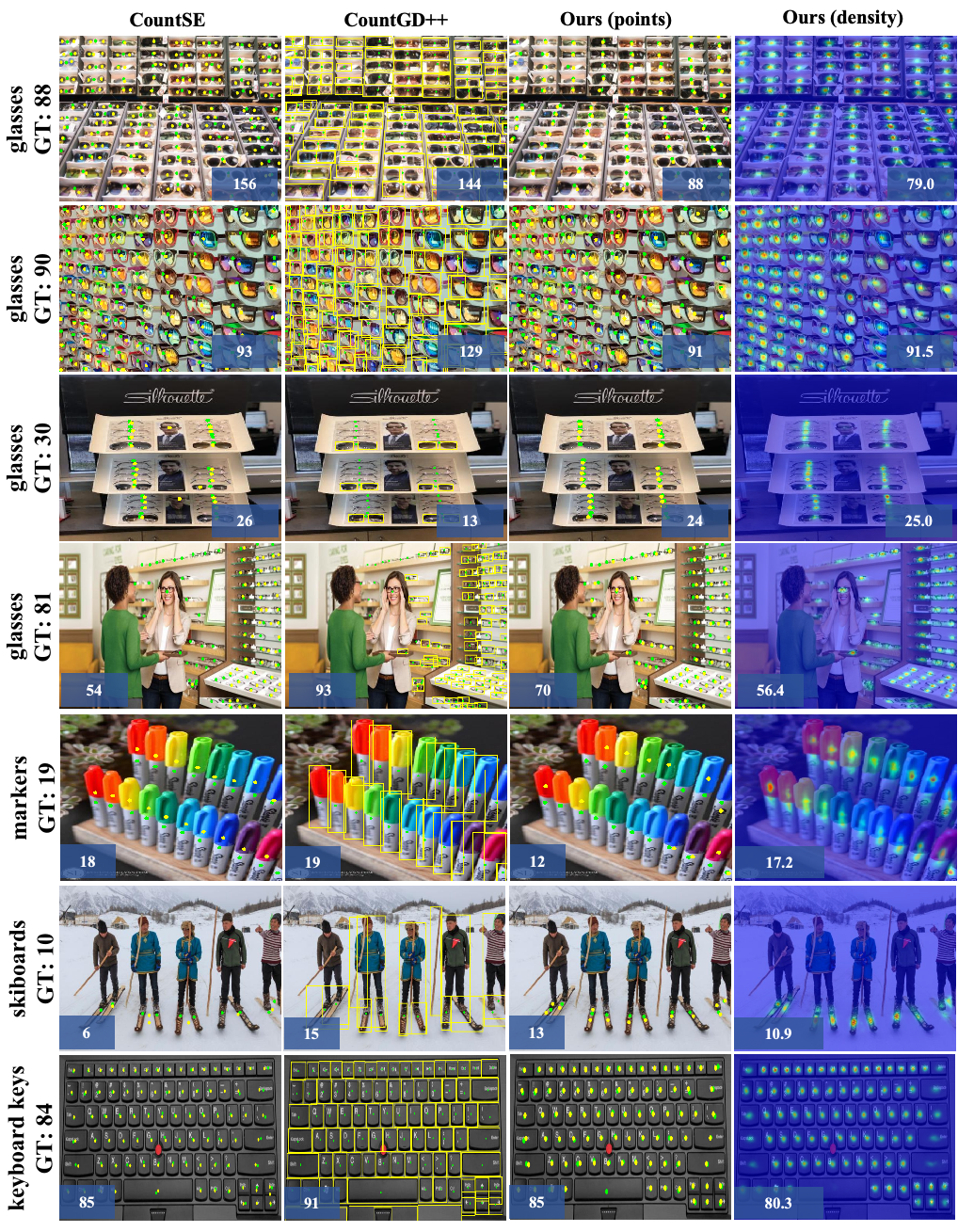}
  \caption{The additional qualitative comparison results.}
  \label{qualitative_more1}
\end{figure*}

\textbf{More Qualitative Results on FSC-147.} Figures \ref{qualitative} and Figure \ref{qualitative_rec8k} show multiple examples that illustrate the limitations of the compared methods. These failures reflect a general phenomenon rather than isolated cases. To substantiate this, Figure \ref{qualitative_more1} presents further cases of object-boundary perception failure (e.g., ``glasses''), and more results on elongated-object localization.

\begin{figure*}[t]
  \centering
  \includegraphics[width=0.85\linewidth]{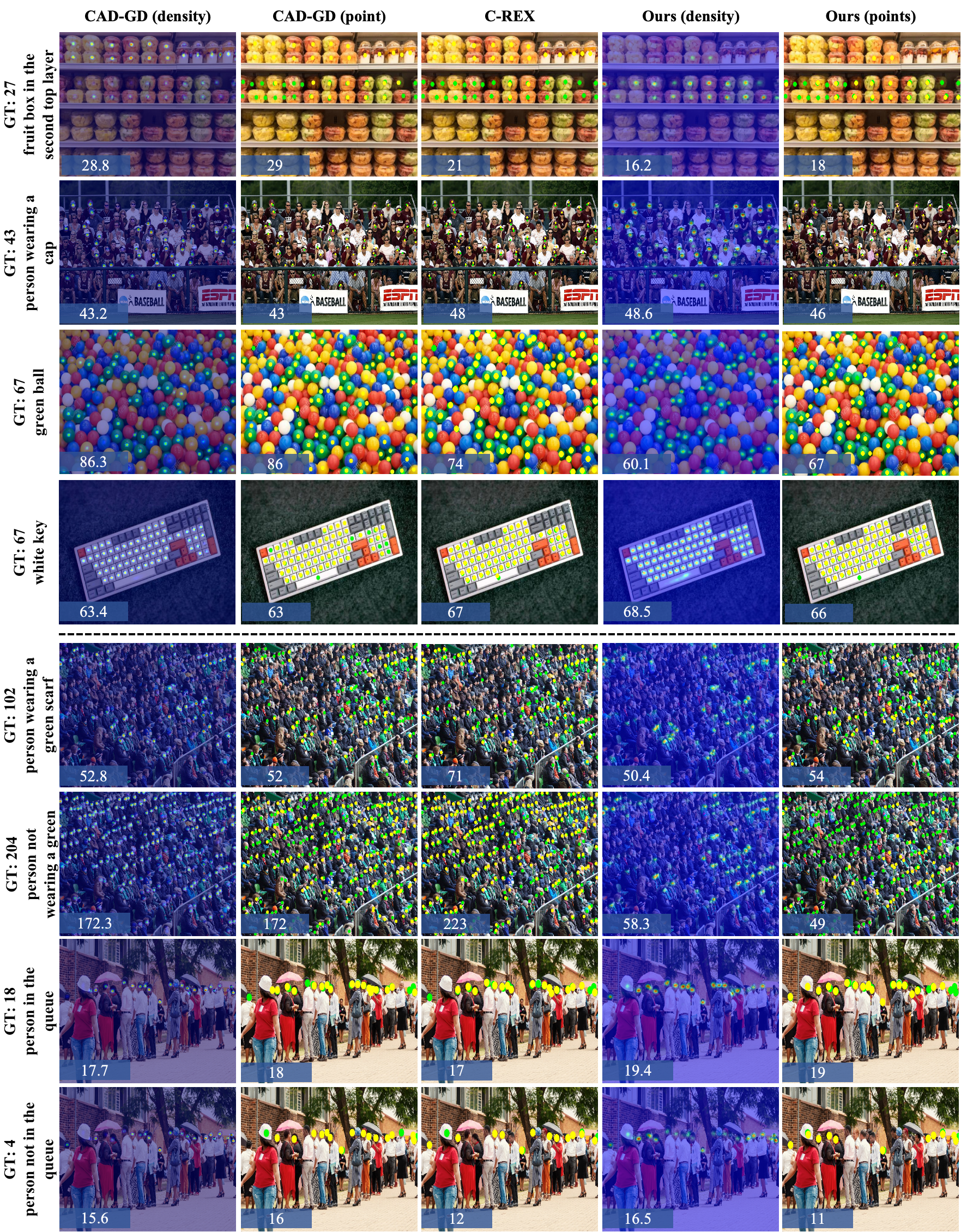}
  \caption{The additional qualitative comparison results on REC-8K, including hard cases.}
  \label{qualitative_more3}
\end{figure*}

\textbf{More Qualitative Results on REC-8K.} Existing methods remain limited by fine-grained text prompts. We added the qualitative results of the same figure with different expressions from the case in Figure \ref{qualitative_rec8k} to Figure \ref{qualitative_more3}. Figure \ref{qualitative_more3} also present fine-grained semantic-understanding failures, together providing a more complete demonstration of the limitations of each method, where all methods handle context-related attribute understanding, none captures negation (``person not in the queue''). 

% \section*{Data (code and model weights)}\label{sec:data}

% For verification and reproducibility, we provide the code and weights at this url (anonymous): \url{https://drive.google.com/drive/folders/18H28ZM0c9yQSsMuqZtEGGtJGANFZ53NW?usp=sharing}.

\newpage
% \begin{figure*}
%   \centering
%   \includegraphics[width=0.8\linewidth]{Figure_MoreQ2.png}
%   \caption{The additional qualitative comparison results on FSC-147.}
%   \label{qualitative_more2}
% \end{figure*}

\end{document}